\documentclass[11pt]{article}

\usepackage[utf8]{inputenc}
\usepackage[T1]{fontenc}
\usepackage{lmodern}
\usepackage{microtype}
\usepackage[a4paper, margin=1in]{geometry}
\usepackage{amsmath, amssymb, amsthm, mathtools}
\usepackage{graphicx}
\usepackage{array}
\usepackage{booktabs}
\usepackage{multirow}
\usepackage{caption}
\usepackage{placeins}
\usepackage{natbib}
\usepackage[colorlinks, allcolors=blue]{hyperref}
\usepackage[capitalize, noabbrev]{cleveref}

\theoremstyle{plain}
\newtheorem{theorem}{Theorem}[section]
\newtheorem{proposition}[theorem]{Proposition}
\newtheorem{lemma}[theorem]{Lemma}

\theoremstyle{definition}
\newtheorem{definition}[theorem]{Definition}

\title{FrameSig-MMD: an $\mathrm{SE}(3)$ signature kernel distributional metric for protein backbones}
\hypersetup{pdftitle={FrameSig-MMD: an SE(3) signature kernel distributional metric for protein backbones}, pdfauthor={Barbora Barancikova, Cristopher Salvi}}
\author{Barbora Barancikova \and Cristopher Salvi}
\date{Imperial College London}

\begin{document}

\maketitle

\begin{abstract}
In response to the need for more principled distributional metrics for protein backbone generative models, we propose FrameSig-MMD.
It sees a backbone as a path in $\mathrm{SE}(3)$ made of the relative motions between consecutive residues, and compares two sets of backbones by the maximum mean discrepancy (MMD) of a signature kernel for Lie-group-valued paths.
The metric is invariant under rigid motions by construction, uses no trained network, has an unbiased estimator, and is approximately an order of magnitude faster to evaluate than the fastest alternative for sets of 100 chains.
We test FrameSig-MMD on controlled perturbations of real backbones of increasing strength, and report how often a statistical test detects each perturbation.
FrameSig-MMD responds to defects in the local backbone geometry, to coordinate noise and to changes in the composition of a set, which among the other distributional metrics only Protein FID, with its pretrained network, also does.
We motivate the metric by comparing models sampled with and without the widely used inference-time modifications, inference annealing and the reduced noise scale, which are known to raise the designability of the samples at the expense of skewing the composition of the generated distribution.
FrameSig-MMD confirms this shift for every model we evaluate, and shows that the increase in the distance to real backbones differs widely between models, underlining the importance of principled distributional metrics in the evaluation of these models.
\end{abstract}

\section{Introduction}\label{sec:protein_intro}

Generating protein backbones is the first step of de novo protein design, where the generated structures serve as starting points for designing binders and for scaffolding functional motifs \citep{watson2023de}.
Many current models represent a backbone by one rigid motion per residue, and train a diffusion or flow matching model on the resulting sequences in $\mathrm{SE}(3)$ \citep{yim2023se, bose2023se, yim2023fast}.
The generated backbones are mostly judged by their designability, i.e. whether an amino acid sequence designed for a backbone is predicted to fold back into it.
To reach a high designability, these models are commonly sampled from a modified version of the equation they were trained on, for example by rescaling the rotation part of the vector field, which is known as inference annealing.
This modification greatly improves the quality of the individual samples, but it is less well understood how it changes the distribution of the generated backbones as a whole.

Several recent works observe that the modified samplers generate a distribution different from that of the training data \citep{lin2024out, geffner2025proteina, faltings2025protein, stark2025protcomposer}.
We contribute our own analysis of nine models, in which the modified samplers generate fewer and more regular shapes.
Measuring this shift beyond aggregate statistics requires a distributional metric, which compares the set of generated backbones with the training data, unlike per-sample scores such as designability.
However, such a metric must not change when a backbone is rotated or translated, so it cannot be computed on coordinates directly.
The distributional metrics proposed so far achieve this invariance through embeddings from pretrained networks or through pairwise structure alignments \citep{geffner2025proteina, faltings2025protein}.
We propose an alternative distributional metric that needs neither, the maximum mean discrepancy (MMD) of a signature kernel for the Lie-group-valued paths of \cref{section:lie-group-sig}, which we call FrameSig-MMD.

Here a backbone is treated as a path in $\mathrm{SE}(3)$ built from the relative motion between consecutive residues, which makes the metric invariant under rigid motions by construction.
Since most of our remaining design choices amount to a choice of inner product on the Lie algebra, the kernel can be computed by solving the Goursat PDE of \citet{salvi2021signature}, and remains characteristic.
On perturbations of real backbones, it is more sensitive to defects in the backbone geometry than the existing metrics, and complements Protein FID \citep{faltings2025protein}, which is more sensitive to repeated proteins and to noise on the coordinates.
It is also the fastest of these metrics to evaluate by an order of magnitude, and, unlike the existing distributional metrics, which can each be zero for two different distributions, it is zero only when the two distributions of backbones are equal.
Using this metric, we find that the sampling modification increases the designability of every model we evaluate and shifts the distribution it generates, while the distance to real backbones grows by anything from a barely measurable amount to several times over, depending on the model.

\paragraph{Contributions} In \cref{app:case_study} we compare the backbones generated by nine models with and without their sampling modification, in terms of secondary structure, structural diversity and the timing of inference annealing.
We derive from this comparison the requirements for a distributional metric (\cref{sec:requirements}).
In \cref{sec:backbone_kernel} we propose a signature kernel for protein backbones, describe the design choices that make it suited to backbone geometry, and reduce its computation to the Goursat PDE of the Euclidean signature kernel (\cref{prop:lie-goursat}).
In \cref{sec:kernel_evaluation} we compare the resulting MMD with the existing distributional metrics on perturbations of real backbones, in evaluation time and in their properties, and in \cref{app:kernel_results} we study the dependence on the size of the sets and ablate the design choices of the kernel.
In \cref{sec:model_evaluation} we use it to evaluate six models trained on the Protein Data Bank (PDB), with and without the modification.
Code is available at \url{https://github.com/Barb0ra/framesig-mmd-lie-solvers}.

\section{Background and related work}

This section describes what a protein backbone is as a geometric object, and how it comes to be represented as a sequence of rigid motions.
We then describe the generative models trained on this representation and the metrics used to evaluate them.
The geometry of a backbone and its secondary structure are described in \cref{app:backbone_geometry}, and for more details about the molecular biology, see \citet{richardson1981anatomy} and \citet{branden2012introduction}.

\subsection{The frame representation}\label{sec:frame_representation}

\begin{figure}[t]
  \centering
  \includegraphics[width=\textwidth]{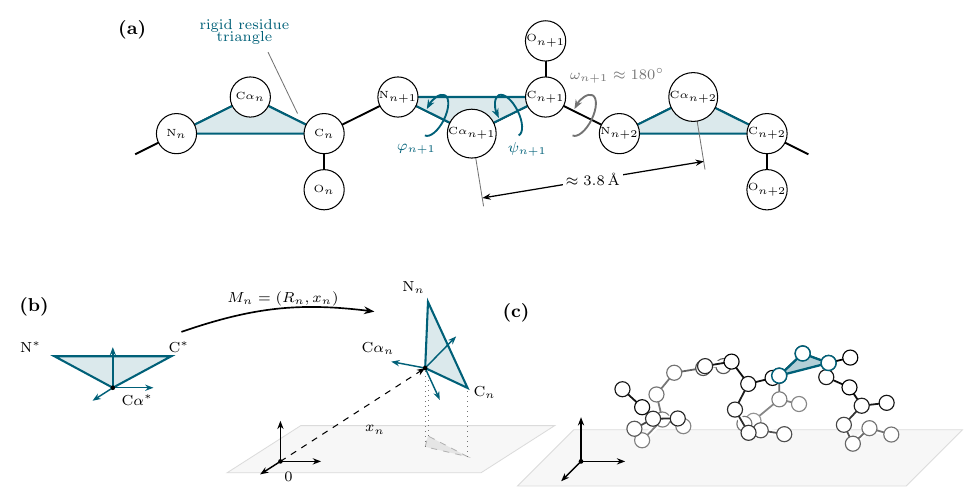}
  \caption{Backbone geometry and the frame representation. (a) Three residues of a backbone, hydrogens omitted.
  The blue triangles are the $\mathrm{N},\mathrm{C}\alpha,\mathrm{C}$ triplets from which the frames are later built.
  The $\mathrm{C}\alpha$--$\mathrm{C}\alpha$ distance and the peptide torsion angle $\omega$ are largely fixed by the local chemistry.
  The two remaining angles $\varphi$ and $\psi$ take a range of values, determining the secondary structure. (b) Construction of the frame representation.
  The $n$th residue frame is the rigid motion $M_n$ carrying the reference triangle $\mathrm{N}^\ast,\mathrm{C}\alpha^\ast,\mathrm{C}^\ast$ onto the position of the residue in space through a rotation $R_n$ and a translation $x_n$. (c) An example rigid residue triangle placed in a nine residue $\alpha$ helix, which the chain in (a) could fold into.}
  \label{fig:backbone-frames}
\end{figure}

Every residue carries a copy of the same idealised rigid triangle drawn in \cref{fig:backbone-frames}(a), so we can describe a backbone by the position and orientation of each triangle.
Following the convention established in \citet{jumper2021highly}, fix an idealised residue in a local coordinate system with the $\mathrm{C}\alpha$ atom at the origin, and let $\mathrm{N}^\ast,\mathrm{C}\alpha^\ast,\mathrm{C}^\ast$ denote the resulting reference coordinates \citep{bose2023se}.
Residue $n$ is then described by the rigid motion that carries the reference triangle onto the observed one, called the residue \emph{frame},
\[
    M_n =
    \begin{pmatrix}
        R_n & x_n\\
        0 & 1
    \end{pmatrix}
    \in\mathrm{SE}(3),
    \qquad
    \mathrm{N}_n = R_n\mathrm{N}^\ast+x_n,
    \quad
    \mathrm{C}_n = R_n\mathrm{C}^\ast+x_n,
\]
so that $x_n$ is the position of $\mathrm{C}\alpha_n$ and $R_n$ gives the orientation of the residue in 3D space, as in \cref{fig:backbone-frames}(b).
For a backbone aligned with the bond geometry described in \cref{sec:backbone_geometry}, the torsion angles $\psi_n$, $\omega_n$ and $\varphi_{n+1}$ determine the relative motion $M_n^{-1}M_{n+1}$.
A backbone of length $N$ is thus a sequence of $N$ residue frames, i.e. an element of $\mathrm{SE}(3)^N$, forming the representation used by recent generative models \citep{yim2023se, bose2023se, yim2023fast}.
Even though the residue triangles are fixed, nothing in the frame representation forces the frames to adhere to other geometric constraints described in \cref{sec:backbone_geometry}, such as the peptide bond length \citep{jumper2021highly, yim2023se}.
Models operating on frames therefore supplement the training objective with auxiliary losses on atom positions and pairwise distances \citep{yim2023se, bose2023se}.

Finally, a protein structure is only defined up to a global rigid motion, i.e. translating and rotating a backbone does not change the structure it describes.
The translational part is handled by centring the structure, so that models are defined on the zero centre of mass subspace \citep{bose2023se, yim2023se}.
Rotation equivariance is encoded into the networks through a geometry-aware attention mechanism called invariant point attention (IPA) \citep{jumper2021highly}.

\subsection{Flow matching}\label{sec:flow_matching}

Flow matching \citep{lipman2023flow, liu2022flow} learns a vector field that, integrated as an ODE, carries samples of a prior distribution to samples of the data distribution.
We place the prior at $t=0$ and the data at $t=1$, so a sample is generated by integrating from $t=0$ up to $t=1$. For a prior sample $z_0$ and a data sample $z_1$, the straight line $z_t=(1-t)z_0+tz_1$ has the constant velocity $z_1-z_0$.
A vector field $v_\theta(z,t)$ is trained to approximate this velocity at $z_t$, over random pairs and times.
Since many pairs have a line through the same point $z$ at time $t$, the squared error is minimised by the average of their velocities, the \emph{marginal field}
\[
    u_t(z)=\mathbb E\bigl[z_1-z_0\mid z_t=z\bigr].
\]
The solution of $\dot z_t=u_t(z_t)$ started from the prior has the distribution of the data at $t=1$ \citep{lipman2023flow}.

Since $z_t=(1-t)z_0+tz_1$, the velocity at $z_t=z$ can be written as $z_1-z_0=(z_1-z)/(1-t)$.
Averaging over the pairs through $z$ therefore yields
\[
    u_t(z)=\frac{\mathbb E[z_1\mid z_t=z]-z}{1-t},
\]
where $\mathbb E[z_1\mid z_t=z]$, the expected data sample given the point $z$, is the \emph{denoised sample}.
A network that predicts it, $\hat z_\theta(z,t)\approx\mathbb E[z_1\mid z_t=z]$, determines the field through $v_\theta(z,t)=\bigl(\hat z_\theta(z,t)-z\bigr)/(1-t)$.

\subsection{Generative models of backbones}\label{sec:backbone_models}

The frame representation is the state space of a family of diffusion and flow matching models.
Each of them generates a backbone by integrating a learned vector field from a draw of a prior on $\mathrm{SO}(3)^N\times\mathbb R^{3N}$.
FrameDiff \citep{yim2023se} is trained by denoising score matching, with the truncated heat kernel \citep{de2022riemannian} supplying the score of the rotation part.
FoldFlow \citep{bose2023se} is trained by flow matching instead, as FoldFlow-Base, as FoldFlow-OT, whose coupling of data and prior samples comes from Riemannian optimal transport, and as a stochastic variant, FoldFlow-SFM.
FrameFlow \citep{yim2023fast} takes FrameDiff's network architecture and trains it as a flow matching model.
FoldFlow-2 \citep{huguet2024sequence} conditions the field on the amino acid sequence through a pretrained protein language model, and generates unconditionally with the sequence fully masked.
QFlow \citep{yue2025reqflow} writes a residue rotation as a unit quaternion instead of a matrix, and interpolates it by spherical linear interpolation.
ReQFlow is QFlow retrained on pairs of prior samples and its own outputs, following the rectification of \citet{liu2022flow}.
All of them are released with weights trained on the Protein Data Bank, and their networks are all built from invariant point attention blocks \citep{jumper2021highly}.

The flow matching models among them apply the construction of \cref{sec:flow_matching} to frames.
The prior is a uniform or an isotropic Gaussian distribution on $\mathrm{SO}(3)$ for each rotation and a standard Gaussian for each translation, restricted to the zero centre of mass subspace \citep{bose2023se, yim2023se, yim2023fast, yue2025reqflow}.
Since the rotation and the translation of a residue are treated separately, the group these models integrate is the direct product $\mathrm{SO}(3)\times\mathbb R^3$ at each residue.
The state at time $t$ is therefore $z_t=(R_t,x_t)\in\mathrm{SO}(3)^N\times\mathbb R^{3N}$, the rotations and positions of all residues. The group operations and the maps $\exp$ and $\log$ of \cref{sec:so3-se3} act componentwise on the residues.
We write $\hat z_\theta(z_t,t)=\bigl(\hat R_\theta(z_t,t),\hat x_\theta(z_t,t)\bigr)$ for the network's output, the predicted rotations and positions.
The straight line of the interpolation is replaced by the exponential interpolation of \cref{sec:paths-lie-groups} for the rotations, and the difference $\hat z_\theta(z,t)-z$ by the logarithm $\log\bigl(R_t^{-1}\hat R_\theta(z_t,t)\bigr)$ of the predicted rotation relative to the current one.

\subsubsection{Sampler modifications}\label{sec:sampler_modifications}

As we discuss in \cref{sec:case_study}, none of the models we study generates its samples by solving the equation it was originally trained to solve.
Each modifies the equation at inference time, which the papers report greatly improves the quality of the individual samples, as judged by the scores of \cref{sec:protein_metrics}.
\cref{tab:backbone-models} in \cref{app:setup} lists the modification used by each model.
With a reduced noise scale, the sampler of a diffusion model multiplies the noise term of the reverse SDE by a factor below one and keeps the drift as trained (\cref{app:reduced-noise}).

\paragraph{Inference annealing}
In the parameterisation above, the trained field carries the state towards the predicted frames, along the exponential interpolation in $\mathrm{SO}(3)^N$ and the straight line in $\mathbb R^{3N}$, at a rate that grows as $t\to1$.
FoldFlow-Base, FoldFlow-OT, FoldFlow-2, FrameFlow, QFlow and ReQFlow multiply the right-hand side of the rotation ODE by $10(1-t)$, which cancels the $1/(1-t)$, and leave the translation ODE as trained \citep{bose2023se, huguet2024sequence, yim2023fast, yue2025reqflow},
\[
    \begin{aligned}
        \text{ODE before:}\qquad
        &&
        \dot R_t
        &=
        R_t\Bigl[\tfrac{1}{1-t}\log\bigl(R_t^{-1}\hat R_\theta(z_t,t)\bigr)\Bigr]^{\wedge},
        &
        \dot x_t
        &=
        \tfrac{1}{1-t}\bigl(\hat x_\theta(z_t,t) - x_t\bigr),
        \\
        \text{ODE after:}\qquad
        &&
        \dot R_t
        &=
        R_t\Bigl[10\log\bigl(R_t^{-1}\hat R_\theta(z_t,t)\bigr)\Bigr]^{\wedge},
        &
        \dot x_t
        &=
        \tfrac{1}{1-t}\bigl(\hat x_\theta(z_t,t) - x_t\bigr),
    \end{aligned}
\]
where $\log$ returns the rotation vector in $\mathbb R^3$ of each residue and $(\cdot)^{\wedge}$ turns it into the corresponding element of $\mathfrak{so}(3)$, as in \cref{sec:so3-se3}.

\subsection{Evaluation metrics}\label{sec:protein_metrics}

A set of generated backbones is usually scored for designability, diversity and novelty.
Diversity and novelty, and the RMSD and the TM-score between two backbones on which all three rely, are defined in \cref{app:metrics}.

Designability asks whether some amino acid sequence folds into the generated structure.
It is measured by a pipeline of two pretrained models, one predicting amino acid sequences from a backbone and one predicting the protein structure from a sequence.
The sequence network, almost always ProteinMPNN \citep{dauparas2022robust}, is sampled eight times to get eight possible amino acid sequences which may fold into the given backbone.
A structure network, almost always ESMFold \citep{lin2023evolutionary}, then folds each of them.
A backbone counts as designable if at least one of the eight refolds has a $\mathrm C\alpha$ RMSD below $2\,\text{\AA}$ to the original backbone.
The designability of a set is the share of its backbones that count as designable \citep{geffner2025proteina}.
Designability is therefore an in silico proxy for whether a sequence can be found that folds into the backbone, and an imperfect one, since natural PDB chains sometimes fail it too \citep{geffner2025proteina, faltings2025protein}.
Designability is now close to saturated, with the designable shares of recent backbone models close to 1 \citep{faltings2025protein, geffner2025proteina}.

Diversity and novelty hence serve as proxy distributional coverage metrics in the backbone literature, where standard distributional metrics on the coordinates do not have the required rotation and translation invariance.
Much of the literature has been developed by optimising these three metrics, which has unsurprisingly introduced distributional alignment problems \citep{lu2025assessing}.

Several recent works identify this problem and propose metrics which compare a whole set of samples with a reference set instead of scoring one structure at a time \citep{geffner2025proteina, faltings2025protein, lu2025assessing}.
\citet{faltings2025protein} motivate theirs by the possibility that a model scores well on all three measures above and still never generates a $\beta$ sheet.
\citet{faltings2025protein} embed each backbone into ESM3 \citep{hayes2025simulating} structure token embeddings, average the embeddings over residues, project the backbone and reference set embeddings onto their 32 leading principal components, fit a Gaussian to each set and report the Fr\'echet distance between the two Gaussians, which they call Protein FID.
The structure tokens read the frames of a full backbone, so a model that generates $\mathrm C\alpha$ atoms alone cannot be scored this way.
\citet{geffner2025proteina} instead train a fold class predictor on the CATH hierarchy with a GearNet encoder \citep{zhang2022protein}, and report the Fr\'echet distance in that encoder's feature space, which they call Fr\'echet protein structure distance (FPSD), and the fold Jensen--Shannon divergence between the predicted class distributions of the two sets (fold JSD).
\citet{faltings2025protein} also define an optimal transport TM-score (OT-TMScore), the optimal transport cost between the two sets when the cost of a pair of structures is one minus the average of its two TM-scores.

Invariance to a global rigid motion of these distributional metrics comes from either the iterative TM-score alignment, or the encoder model producing invariant embeddings by construction.

\subsection{Signature methods}\label{sec:signature-methods}

The metric we propose in \cref{sec:backbone_kernel} is built on the signature, a description of a path which needs no trained network, and on its kernel \citep{kiraly2019kernels, salvi2021signature}, which compares two distributions of paths through the MMD.
We recall both in \cref{app:signatures}, first for paths in $\mathbb R^d$ and then for paths in a Lie group, together with other uses of signatures in machine learning.

\section{Requirements for a distributional metric}\label{sec:requirements}

Designability, diversity and novelty, the metrics of \cref{sec:protein_metrics}, score the samples one structure or one pair at a time, so a model can do well on all three without its samples following the training distribution.
All of these models also modify the equation they were trained on at inference time, as described in \cref{sec:sampler_modifications}, which is what they need in order to reach a competitive designable share.
It is then natural to ask whether this modification is also what moves their samples away from the training distribution.
Indeed, much of the recent literature observes that the modification raises designability at the expense of diversity, usually read as a favourable trade-off, since backbones that cannot be realised as proteins are of no use.
In Proteina's words, the practice is ``effectively modifying the generated distribution towards more well-structured protein backbones'' \citep{geffner2025proteina}.

In \cref{app:case_study} we review these observations and make a more granular analysis of how these sampling modifications change the generated distribution of backbones.
We do this to see what a good distributional metric needs to capture in order to evaluate these models against each other, and as a case study of what happens if a literature largely develops without access to one.
For each of nine models we compare 256 chains of 100 residues generated with the sampling modification with 256 generated without it, which we call \emph{as trained}, and with 529 chains of 80 to 120 residues from the PDB, which we call the \emph{PDB backbones} (\cref{app:setup}).
Every modified set has less coil and shorter loops than its set as trained, and most also have longer and more regular helices (\cref{fig:case-study-descriptors}).
Clustering each set by TM-score at a threshold of $0.5$ (\cref{sec:structural_diversity}), every modified set also falls into far fewer clusters than its set as trained, and its largest clusters hold a much larger share of the chains (\cref{fig:case-study-clusters}).
The gain in designability therefore comes with the models generating a few specific, more regular shapes much more often.

We leave open whether and when the sampling modification is beneficial, since the answer seems to depend on the model and is better given by an expert in de novo protein design.
It was, however, introduced because the trained vector fields do not generate samples of satisfactory quality, and the long-term aim is to train models that do not need it.
The question we focus on instead is whether a model learns the distribution of its training data.
Summary statistics such as the coil share or the number of clusters show only a small part of how well a model approximates this distribution.
The same is true of the widely used diversity metric, which looks only at the generated set and not at the training data.

A metric that compares the generated set with the training data as whole distributions should be invariant under rigid motions of a chain, since a backbone is only defined up to its position and orientation in space.
It should also detect both shortcomings seen in this analysis, which lie at opposite ends of the trade-off.
The sets as trained are diverse but contain many undesignable backbones, while the modified sets are designable but dominated by a few regular shapes.
The metric therefore has to respond both to defects in the geometry of single backbones and to the composition of the set as a whole.
Finally, it should be reasonably fast to evaluate.

Ideally, the metric should also be zero only when the two distributions are equal, and have an unbiased estimator so that values computed from sets of different sizes can be compared.
As we will see in \cref{sec:kernel_evaluation}, the distributional metrics proposed so far meet these requirements only in part.
Protein FID, FPSD and fold JSD compare embeddings from a trained network, so both their speed and the quality of their representation depend on the choice of network.
FPSD, fold JSD and OT-TMScore read only the C$\alpha$ atoms, so they cannot see a defect that leaves the C$\alpha$ atoms in place, such as a rotation of every frame about its C$\alpha$ atom.
Each of them can be zero for two different distributions: Protein FID and FPSD compare only the mean and the covariance of the embeddings, fold JSD only the distribution of predicted fold classes, and OT-TMScore cannot separate two distributions that differ only in the frames.
None of them is computed with an unbiased estimator.

\section{A signature kernel metric for protein backbones}\label{sec:backbone_kernel}

We propose the Lie group signature kernel of \cref{section:lie-group-sig} as a distributional metric for protein backbones, through the MMD of \cref{section:sig-kernel}.
A backbone is a sequence of residue frames in $\mathrm{SE}(3)$, which can be read as a path in $\mathrm{SE}(3)$ by exponential interpolation.
We specify the design choices that make this path suited to comparing distributions of backbones.
We then show that the kernel can be computed by solving the Goursat PDE as implemented in standard signature kernel libraries, and that it remains characteristic under these choices.

\subsection{Backbones as paths in \texorpdfstring{$\mathrm{SE}(3)$}{SE(3)}}\label{sec:backbone-paths}

Let $M_1,\dots,M_N\in\mathrm{SE}(3)$ be the residue frames of a backbone with $N$ residues, as defined in \cref{sec:frame_representation}.
The increment from residue $n$ to residue $n+1$ is the relative motion
\[
    \Delta_n := M_n^{-1}M_{n+1}\in\mathrm{SE}(3),
    \qquad
    n=1,\dots,N-1.
\]
A rigid motion $h\in\mathrm{SE}(3)$ of the whole backbone replaces every frame $M_n$ by $hM_n$, and $(hM_n)^{-1}(hM_{n+1})=\Delta_n$.
Any function of these increments therefore has the invariance under left translation of \cref{section:lie-group-sig}, and equivalently the rigid motion invariance required for protein backbones.

In protein backbones, all increments are close to one common screw motion, a translation of about $3.8\,\text{\AA}$ between consecutive $\mathrm{C}\alpha$ atoms combined with a rotation by a large angle.
The differences between increments are smaller than this common motion.
Without centring, the path of every backbone is close to a straight line along this common motion, and the norm of its signature depends mostly on the chain length.
Increments in $\beta$ strands turn by close to $\pi$, where the logarithm of \cref{sec:so3-se3} is not unique.
A small change of such an increment can flip the axis of its rotation vector, which changes the path discontinuously.
We therefore centre the increments by a fixed element $\bar M\in\mathrm{SE}(3)$, a bi-invariant group mean (defined through the group exponential) \citep{pennec2012exponential} of the increments of a fixed set $\mathcal T$ of real backbones, which we call the \emph{calibration backbones}.
With $N^{(j)}$ and $\Delta^{(j)}_n$ the chain length and the increments of the $j$-th calibration backbone, $\bar M$ is a solution of
\[
    \sum_{j=1}^{|\mathcal T|}\sum_{n=1}^{N^{(j)}-1}\log\bigl(\bar M^{-1}\Delta^{(j)}_n\bigr)=0.
\]
We compute $\bar M$ with the fixed-point iteration of \citet{pennec2012exponential} started at the first increment of the first calibration backbone.
The centred increments $\bar M^{-1}\Delta_n$ are again group elements, so they describe a centred backbone $\hat M_1:=M_1$, $\hat M_{n+1}:=\hat M_n\bar M^{-1}\Delta_n$.
The \emph{twist} of residue $n$ is the centred increment written in the coordinates of \cref{sec:so3-se3},
\[
    \xi_n := \log\bigl(\bar M^{-1}M_n^{-1}M_{n+1}\bigr) = (\rho_n,\theta_n)\in\mathbb R^6,
\]
with translational part $\rho_n$ and rotational part $\theta_n$.
By \cref{sec:paths-lie-groups,section:lie-group-sig} the twists are the left-trivialised derivative of the exponential interpolation of the centred backbone, so its signature is the signature of its Lie algebra path, the piecewise linear path $n\mapsto\sum_{i=1}^{n}\xi_i$ in $\mathfrak{se}(3)\cong\mathbb R^6$.
We now scale and augment this path so that it still corresponds to a path in a Lie group.
It turns out that most of these choices are a choice of inner product on the Lie algebra.

\subsection{Inner products on \texorpdfstring{$\mathfrak{se}(3)$}{se(3)}}\label{sec:se3-inner-products}

The twists have a rotational part in radians and a translational part in \aa ngstr\"om, and there is no canonical way to weigh one against the other.
An inner product on $\mathfrak{se}(3)\cong\mathbb R^6$ can be written in the form $\langle\xi,\zeta\rangle_W:=(W\xi)^\top(W\zeta)$ for an invertible matrix $W\in\mathbb R^{6\times6}$.
\begin{lemma}[Scaled increments]\label{lem:scaled-increments}
Let $x$ and $y$ be continuous and piecewise continuously differentiable paths in $\mathbb R^d$ and let $W\in\mathbb R^{d\times d}$ be invertible.
The kernel \eqref{eqn:sig-kernel} of $x$ and $y$ with $\langle\cdot,\cdot\rangle_W$ in place of the Euclidean inner product is the signature kernel \eqref{eqn:sig-kernel} of $Wx$ and $Wy$.
\end{lemma}
\begin{proof}
The derivative of $Wx$ is $W\dot x_t$, so
\[
    S(Wx)^{(\ell)}_{a,s}=\int_{a<t_1<\dots<t_\ell<s}W\dot x_{t_1}\otimes\dots\otimes W\dot x_{t_\ell}\,dt_1\dots dt_\ell=W^{\otimes\ell}S(x)^{(\ell)}_{a,s},
\]
where $W^{\otimes\ell}$ is the linear map with
\[
    W^{\otimes\ell}(u_1\otimes\dots\otimes u_\ell)=Wu_1\otimes\dots\otimes Wu_\ell.
\]
For $u_1,\dots,u_\ell,v_1,\dots,v_\ell\in\mathbb R^d$ as in \cref{section:sig-kernel},
\[
    \bigl\langle W^{\otimes\ell}(u_1\otimes\dots\otimes u_\ell),\,W^{\otimes\ell}(v_1\otimes\dots\otimes v_\ell)\bigr\rangle
    =
    \prod_{i=1}^{\ell}(Wu_i)^\top(Wv_i)
    =
    \langle u_1\otimes\dots\otimes u_\ell,\,v_1\otimes\dots\otimes v_\ell\rangle_W,
\]
so by bilinearity $\langle S(Wx)^{(\ell)},S(Wy)^{(\ell)}\rangle=\langle S(x)^{(\ell)},S(y)^{(\ell)}\rangle_W$ at every level.
\end{proof}
We now choose how the Lie algebra coordinates are weighed against each other, through one of three choices of $W$.
Let $\Sigma$ be the sample covariance of the twists $\xi_n$ of the calibration backbones and $\mu_{\max}$ its largest eigenvalue.
The three choices are
\[
    W_{\mathrm{id}} = I_6,
    \qquad
    W_{\mathrm{standardised}} = \operatorname{diag}(\Sigma)^{-1/2},
    \qquad
    W_{\mathrm{whitened}} = (\Sigma+\varepsilon\mu_{\max}I_6)^{-1/2},
\]
where $\operatorname{diag}(\Sigma)$ is $\Sigma$ with its off-diagonal entries set to zero and $\varepsilon>0$ is a regulariser.
The unscaled choice is the Euclidean inner product of the coordinates $(\rho,\theta)$.
The standardised choice gives each of the six coordinates unit variance.
Without the regulariser, whitening gives every direction in $\mathfrak{se}(3)$ unit variance, so that a twist is measured against the spread of the twists of the calibration backbones in each direction.
The regulariser is needed because the bond lengths and angles of real backbones vary little (\cref{sec:backbone_geometry}), so $\Sigma$ has small eigenvalues in the directions of $\mathfrak{se}(3)$ that change them, and without it those directions would dominate the inner product.
A twist along an eigenvector of $\Sigma$ with eigenvalue $\mu$ is multiplied by $(\mu+\varepsilon\mu_{\max})^{-1/2}$, so a smaller $\varepsilon$ gives more weight to deviations from idealised backbone geometry.
In \cref{sec:kernel_hyperparameters} we show that whitening is the best of the three choices for our protein backbone metric.

\subsection{Path augmentations}\label{sec:path-augmentations}

We now describe several other augmentations of the Lie algebra path.
Before taking the signature, we multiply the Lie algebra path by a matrix $W$ and a scalar $\lambda$, append a time channel and a contact channel, and multiply the result by $N^{-\alpha}$ for a backbone with $N$ residues.
The increments of the Lie algebra path become $\lambda W\xi_n$, with $\lambda>0$ and the invertible matrix $W\in\mathbb R^{6\times6}$ of \cref{sec:se3-inner-products}.
The scalar $\lambda$ is set so that the scaled non-augmented Lie algebra paths have a chosen mean length $L$ over the calibration backbones.
Multiplying a path by a scalar multiplies level $\ell$ of its signature by the $\ell$-th power of that scalar, as noted in \cref{section:sig-kernel}, so $\lambda$ sets the relative weight of the levels in the kernel.
By the factorial decay of \cref{section:sig-properties}, level $\ell$ of the signature of a path of length $L$ has norm at most $L^\ell/\ell!$, so the levels well above $L$ contribute little to the kernel \citep{lee2023signature}.
Level one is the sum of the twists, while the higher levels depend on their order along the chain, as the L\'evy area does at level two.
A smaller $L$ therefore gives the sum of the twists more weight in the kernel.
\citet{alden2025signature} find that the power of a signature MMD test depends strongly on this scale.
We therefore treat $L$ as a hyperparameter and vary it in \cref{sec:kernel_hyperparameters}.

We append a time channel with the same increment at every residue, so that the signature is not invariant under reparametrisation and determines the path, as described in \cref{section:sig-properties}.
We also append a \emph{contact channel}, which records for each residue how many other residues lie close to it.
This is needed because a rigid bend of one half of the chain against the other changes the shape of the backbone substantially, but changes only one increment of the Lie algebra path.
The contact count $q_n$ of residue $n$ is the number of residues whose $\mathrm{C}\alpha$ atom lies within $10\,\text{\AA}$ of $\mathrm{C}\alpha_n$, leaving out the residues at most two positions away along the chain, which are always close.
So that $q_n$ changes continuously with the coordinates, each residue is counted with a weight that falls smoothly from one to zero around $10\,\text{\AA}$,
\[
    q_n := \sum_{|m-n|\ge3}\frac{1}{1+\exp\bigl((\|x_m-x_n\|-10\,\text{\AA})/0.5\,\text{\AA}\bigr)}.
\]

We set the size of both channels by the time step $\delta$ and the contact weight $\kappa$, relative to $\bar s$, the mean of $\|\lambda W\xi_n\|$ over all twists of the calibration backbones, so that the meaning of $\delta$ and $\kappa$ does not depend on the choice of $W$ and $L$.
The time channel has increments $\delta\bar s$ and the contact channel $\kappa\bar s\,(q_{n+1}-\bar q)/\bar d$, where $(q_{n+1}-\bar q)/\bar d$ is the standardised contact count, with $\bar q$ the mean contact count over the residues of the calibration backbones and $\bar d$ the mean of $|q_{n+1}-\bar q|$ over the calibration backbones.

For the kernel to be a good similarity measure on protein backbones, we would like it to be largely agnostic to small differences in chain length and respond to them only as they get large.
With a single $\lambda$ for all backbones, however, the length of the scaled Lie algebra path grows roughly linearly in $N$, so the kernel puts much more weight on the higher levels for long chains than for short ones.
We therefore multiply the whole path by $N^{-\alpha}$ with a length exponent $0\leq\alpha\leq1$, which slows this growth from $N$ to $N^{1-\alpha}$.
With $\xi^{(j)}_n$ the twists of the $j$-th calibration backbone, the scalar $\lambda$ is then given by solving
\begin{equation}\label{eqn:path-scale}
    \frac{1}{|\mathcal T|}\sum_{j=1}^{|\mathcal T|}\bigl(N^{(j)}\bigr)^{-\alpha}\sum_{n=1}^{N^{(j)}-1}\|\lambda W\xi^{(j)}_n\| = L.
\end{equation}

Altogether, the augmented Lie algebra path of a backbone is the piecewise linear path $X$ in $\mathbb R^8$ through the points $X_0=0$ and
\[
    X_n = N^{-\alpha}\sum_{i=1}^{n}\Bigl(\lambda W\xi_i,\ \delta\bar s,\ \kappa\bar s\,\frac{q_{i+1}-\bar q}{\bar d}\Bigr),
    \qquad
    n=1,\dots,N-1.
\]
Both new channels are invariant under rigid motions, since the time channel does not depend on the coordinates and the contact counts depend only on distances between $\mathrm{C}\alpha$ atoms.
Let $c$ be the path in $\mathbb R^2$ from zero with increments $(1,\,q_{n+1}-\bar q)$.
It is its own Lie algebra path, so together with the centred backbone it forms a path in the direct product Lie group $\mathrm{SE}(3)\times\mathbb R^2$ with Lie algebra $\mathfrak{se}(3)\times\mathbb R^2\cong\mathbb R^8$.
By \cref{lem:scaled-increments}, multiplying the twists by $\lambda W$ and the two channels by $\delta\bar s$ and $\kappa\bar s/\bar d$ is the same as taking the inner product $\langle\cdot,\cdot\rangle_{\widetilde W}$ on $\mathfrak{se}(3)\times\mathbb R^2$, with the block-diagonal matrix $\widetilde W=\operatorname{diag}(\lambda W,\,\delta\bar s,\,\kappa\bar s/\bar d)$, so the results of \cref{section:lie-group-sig} apply to $X$ unchanged.
Multiplying by $N^{-\alpha}$ is the Lie algebra scaling of the path by $N^{-\alpha}$ in the sense of \citet[Definition~13]{lee2020path}, which multiplies level $\ell$ of the signature by $N^{-\alpha\ell}$ \citep[Proposition~23]{lee2020path}.

\subsection{Computing the kernel}\label{sec:kernel-computation}

The kernel \eqref{eqn:lie-sig-kernel} of two paths in a Lie group is defined in \cref{section:lie-group-sig} for any choice of inner product on $\mathfrak g$.
We now show that, as in the Euclidean case of \cref{section:sig-kernel}, it solves the Goursat problem \eqref{eqn:goursat}.
\begin{proposition}[Goursat problem on a Lie group]\label{prop:lie-goursat}
Let $G$ be a Lie group with Lie algebra $\mathfrak g$ and an inner product $\langle\cdot,\cdot\rangle_{\mathfrak g}$, and let $\gamma,\eta\in\mathcal P([a,b],G)$ with left-trivialised derivatives $\gamma'$ and $\eta'$.
The kernel \eqref{eqn:lie-sig-kernel} satisfies
\[
    k(\gamma,\eta)_{s,t}
    =
    1+\int_a^s\!\!\int_a^t k(\gamma,\eta)_{u,v}\,\langle\gamma'_u,\eta'_v\rangle_{\mathfrak g}\,dv\,du,
\]
and wherever $\gamma'_s$ and $\eta'_t$ are continuous
\[
    \frac{\partial^2}{\partial s\,\partial t}\,k(\gamma,\eta)_{s,t}
    =
    \langle\gamma'_s,\eta'_t\rangle_{\mathfrak g}\,k(\gamma,\eta)_{s,t},
    \qquad
    k(\gamma,\eta)_{a,t}=k(\gamma,\eta)_{s,a}=1.
\]
\end{proposition}
\begin{proof}
Let $W$ be an invertible matrix with $\langle u,v\rangle_{\mathfrak g}=(Wu)^\top(Wv)$.
By \cref{section:lie-group-sig}, $S(\gamma)=S(x)$ and $S(\eta)=S(y)$ for the Lie algebra paths $x$ and $y$ of $\gamma$ and $\eta$.
Note that here the meaning of $S$ depends on its argument: $S(\gamma)$ is the Lie group signature in $T((\mathfrak g))\cong T((\mathbb R^d))$ and $S(x)$ is the Euclidean signature in $T((\mathbb R^d))$, and the two are equal entry by entry.
With \cref{lem:scaled-increments}, the kernel of $\gamma$ and $\eta$ is therefore the Euclidean signature kernel of $Wx$ and $Wy$,
\[
    k(\gamma,\eta)_{s,t}
    =\sum_{\ell\geq0}\bigl\langle S(\gamma)^{(\ell)}_{a,s},\,S(\eta)^{(\ell)}_{a,t}\bigr\rangle_{\mathfrak g^{\otimes\ell}}
    =\sum_{\ell\geq0}\bigl\langle S(Wx)^{(\ell)}_{a,s},\,S(Wy)^{(\ell)}_{a,t}\bigr\rangle_{(\mathbb R^d)^{\otimes\ell}}
    =k(Wx,Wy)_{s,t}.
\]
By \citet[Theorem~2.5 and Remark~2.6]{salvi2021signature}, $k(Wx,Wy)$ satisfies
\[
    k(Wx,Wy)_{s,t}=1+\int_a^s\!\!\int_a^t k(Wx,Wy)_{u,v}\,(W\gamma'_u)^\top(W\eta'_v)\,dv\,du,
\]
and the Goursat problem \eqref{eqn:goursat} wherever $\gamma'_s$ and $\eta'_t$ are continuous, since $W\gamma'_u$ and $W\eta'_v$ are the derivatives of $Wx$ and $Wy$.
Since $(W\gamma'_u)^\top(W\eta'_v)=\langle\gamma'_u,\eta'_v\rangle_{\mathfrak g}$, these are the two equations of the proposition.
\end{proof}
The proposition holds for any inner product on $\mathfrak g$, so it applies to the path of a backbone in $\mathrm{SE}(3)\times\mathbb R^2$ with the inner product given by the constant factors of \cref{sec:path-augmentations}.
We can therefore compute the kernel of two backbones as the signature kernel \eqref{eqn:sig-kernel} of their augmented Lie algebra paths $X$ and $Y$, which are piecewise linear paths in $\mathbb R^8$.
We use a finite difference scheme for the Goursat problem \eqref{eqn:goursat} \citep{salvi2021signature}, as implemented in the library pySigLib \citep{shmelev2025pysiglib}.
The grid of the scheme has one cell per pair of increments, and at dyadic order $m$ each cell is split into $2^m\times2^m$ cells, which lowers the discretisation error \citep{salvi2021signature}.
The order is set in \cref{sec:kernel_evaluation}.

\subsection{Normalisation}\label{sec:kernel-normalisation}

The scaling of \cref{sec:path-augmentations} sets which levels of the signature the kernel weighs, but it fixes only the mean path length over the calibration backbones.
The lengths of single paths still vary with their chain length and conformation, and the norm of a signature can grow exponentially with the length of the path, since a straight path of length $L$ has $k(X,X)=\|S(X)\|^2=\sum_{\ell\geq0}L^{2\ell}/(\ell!)^2$ by \citet[Equation~1.16]{cass2024lecture}.
Without a normalisation, the distance between two signatures is therefore dominated by their norms.
A standard remedy is the tensor normalisation of \cref{section:sig-kernel}, which, unlike the scaling of \cref{sec:path-augmentations}, rescales each path by a factor that depends on the norm of its signature, and which \citet{lee2020path} use for paths in Lie groups.
In the form used by \citet{chevyrev2018signature}, every path is rescaled so that its self-kernel $k(X,X)$ becomes
\[
    \begin{cases}
        k(X,X), & k(X,X)\leq C,\\
        2C-C^2/k(X,X), & k(X,X)>C,
    \end{cases}
\]
for a constant $C\geq1$.
This, however, undoes part of the scaling of \cref{sec:path-augmentations}: the paths it rescales lose the balance of levels set by $L$ and the dependence on chain length set by $\alpha$.
We therefore instead remove the norms by dividing the kernel by the self-kernels, leaving the paths unchanged,
\[
    \tilde k(X,Y) := \frac{k(X,Y)}{\sqrt{k(X,X)\,k(Y,Y)}},
\]
so that $\tilde k(X,X)=1$ and $|\tilde k(X,Y)|\leq1$.
This \emph{cosine normalisation} is the standard normalisation of a kernel \citep{toth2019bayesian}.
In \cref{sec:kernel_hyperparameters} we compare it with the tensor normalisation and confirm it is a better choice for backbones.
The metric between two sets of backbones, which we call FrameSig-MMD, is the unbiased estimate \eqref{eqn:mmd-estimator} of the squared MMD with the kernel $\tilde k$.
With this estimate as its statistic, the kernel two-sample test of \cref{section:sig-kernel} applies.

We measure the distance between two paths $X$ and $Y$ by the length $\|X-Y\|_1$ of $X-Y$ as in \cref{section:sig-properties}, and call a set of paths compact if it is compact for this distance.
This means that every sequence of paths in the set has a subsequence that converges, in this distance, to a path in the set.
The signature kernel is universal in the sense of \citet[Definition~4]{steinwart2001influence} on compact sets of paths that start at the origin and have a strictly increasing coordinate (\cref{section:sig-properties}) \citep[Theorem~3]{kiraly2019kernels}.
It is also continuous, so its cosine normalisation is universal too \citep[Proposition~8]{steinwart2001influence}, and a continuous universal kernel on a compact set is characteristic \citep{gretton2008kernel}.
The backbones we compare have a bounded number of residues and bounded increments, so each path $X$ is given by finitely many numbers in a closed and bounded range, and with their strictly increasing time channel these paths lie in such a set.
Since a path determines its backbone up to a rigid motion, the MMD with $\tilde k$ is zero only between equal distributions of backbones, up to rigid motions.

The metric is therefore invariant under rigid motions, zero only between equal distributions of backbones and has an unbiased estimator, as required in \cref{sec:requirements}.
The remaining requirements are that it responds to defects in the geometry of single backbones and to the composition of the set, and that it is fast to evaluate.
In \cref{sec:kernel_evaluation} we test them on real backbones and their perturbations, and compare the metric with the existing metrics.

\section{Evaluating FrameSig-MMD}\label{sec:kernel_evaluation}

We now test whether FrameSig-MMD meets the remaining requirements of \cref{sec:requirements}, and compare it with the existing distributional metrics.
To do this, we take sets of real backbones, perturb them in known ways and at controlled strengths, and record at which strength each metric detects the change.
We first change the composition of a set while leaving every backbone in it unchanged, similarly to how the sampling modifications in \cref{sec:case_study} shift the generated sets towards a few regular shapes.
We then introduce defects in the geometry of single backbones, such as stretched peptide bonds and missing residues.
We also add noise independently to every residue, which imitates a model that has learned the data only approximately.
We then compare the time it takes to evaluate each metric (\cref{sec:kernel_speed}) and summarise how the metrics meet the requirements of \cref{sec:requirements} (\cref{sec:framesig_properties}).
Finally, in \cref{app:kernel_results} we ablate the design choices of \cref{sec:backbone_kernel} (\cref{sec:kernel_hyperparameters}) and study how the values of the metrics depend on the size of the sets (\cref{sec:sample_size}).

\subsection{Setup}\label{sec:kernel_evaluation_setup}

We use the PDB backbones of \cref{sec:case_study}, from which we draw sets of 100 backbones.
We call two such sets with no protein in common a \emph{null pair}, since both are drawn from the same distribution.
A \emph{test pair} is a null pair in which the second set is perturbed.

The metrics we compare have different scales, so we turn each of them into a two-sample test of whether the two sets of a pair come from the same distribution.
The threshold of a metric is the 95th percentile of its value over 5000 null pairs, and the test rejects this hypothesis for a pair when the value of the metric lies above the threshold.
The \emph{detection rate} is the share of 200 test pairs that are rejected, and the false positive rate is the share of 500 further null pairs that are rejected.
They estimate the power and the level of the test \citep{gretton2008kernel}.
We take the threshold from null pairs, so that the same procedure applies to every metric.

We compare FrameSig-MMD with the distributional metrics described in \cref{sec:protein_metrics}, which are Protein FID, FPSD, fold JSD and OT-TMScore.
We also report three summary metrics.
Unlike the distributional metrics, a summary metric is computed from a single set, so to compare two sets we take the difference of their scores.
These are the designable share, the diversity of the designable chains, and the fold score of \citet{geffner2025proteina}, which is high when the fold classifier behind FPSD assigns each backbone confidently to one fold class and the backbones of a set cover many classes.
We leave out novelty, which compares the samples with the training set, since our backbones are themselves training chains.

To compare all metrics on one scale, we define the \emph{response} of a metric, which measures the change in a metric relative to its typical noise level.
For a distributional metric with value $v$ on a test pair, median $m$ over the null pairs and threshold $\tau$, the response is
\[
    \frac{|v-m|}{\tau-m}.
\]
For a summary metric with score $s$ on the perturbed set and $s_0$ on the unperturbed set, the response is $|s-s_0|/q$, where $q$ is the 95th percentile of the absolute difference between the scores of the two sets of a null pair.
In both cases, a response of 1 means that the change has reached a size that only 5\% of null pairs exceed.
For the changes in set composition, which only choose among the existing backbones, we compute the response from the mean value over the 200 test pairs.
The backbone defects and the noise create new backbones, for which computing the designable share is slow (\cref{sec:kernel_speed}), so there we compute the response of every metric on a single test pair.

For FrameSig-MMD we use the unbiased MMD estimator \eqref{eqn:mmd-estimator} with the kernel of \cref{sec:backbone_kernel}.
Its settings are whitening with regulariser $\varepsilon=10^{-3}$, path length $L=13$, time step $\delta=0.25$, contact weight $\kappa=0.5$, length exponent $\alpha=0.5$, centred increments and cosine normalisation, which we vary in \cref{sec:kernel_hyperparameters}.
As the calibration backbones of \cref{sec:backbone_kernel} we use the 102 chains selected in the same way as the PDB backbones (\cref{sec:case_study}) among the monomers released after 20 July 2023, and the quantities computed from them are kept fixed in all experiments.
We solve the Goursat problem at dyadic order 2, and at order 3 for the chains with missing residues, with the null pairs for that experiment also solved at order 3.
We chose these settings by comparing how often they detect the $\mathrm{C}\alpha$ noise of $0.2\,\text{\AA}$ and the repeated proteins, with half of each set distinct, in sets of 50 calibration backbones.
The choice of whitening and centring was clear, since FrameSig-MMD rarely detects the $\mathrm{C}\alpha$ noise without them.
A longer path and a smaller regulariser both helped detect repeated proteins, but they also make the Goursat problem harder to solve accurately.
We therefore chose a path length and a regulariser for which dyadic order 2 is in general sufficient.
We set the length exponent to $\alpha=0.5$, between no scaling and full scaling by the length of the chain.
The cosine normalisation is motivated in \cref{sec:kernel-normalisation}, and the time step and the contact weight were set to moderate values without further search.

\subsection{Perturbations of real backbones}\label{sec:kernel_perturbations}

\begin{figure}[t]
  \centering
  \includegraphics[width=\textwidth]{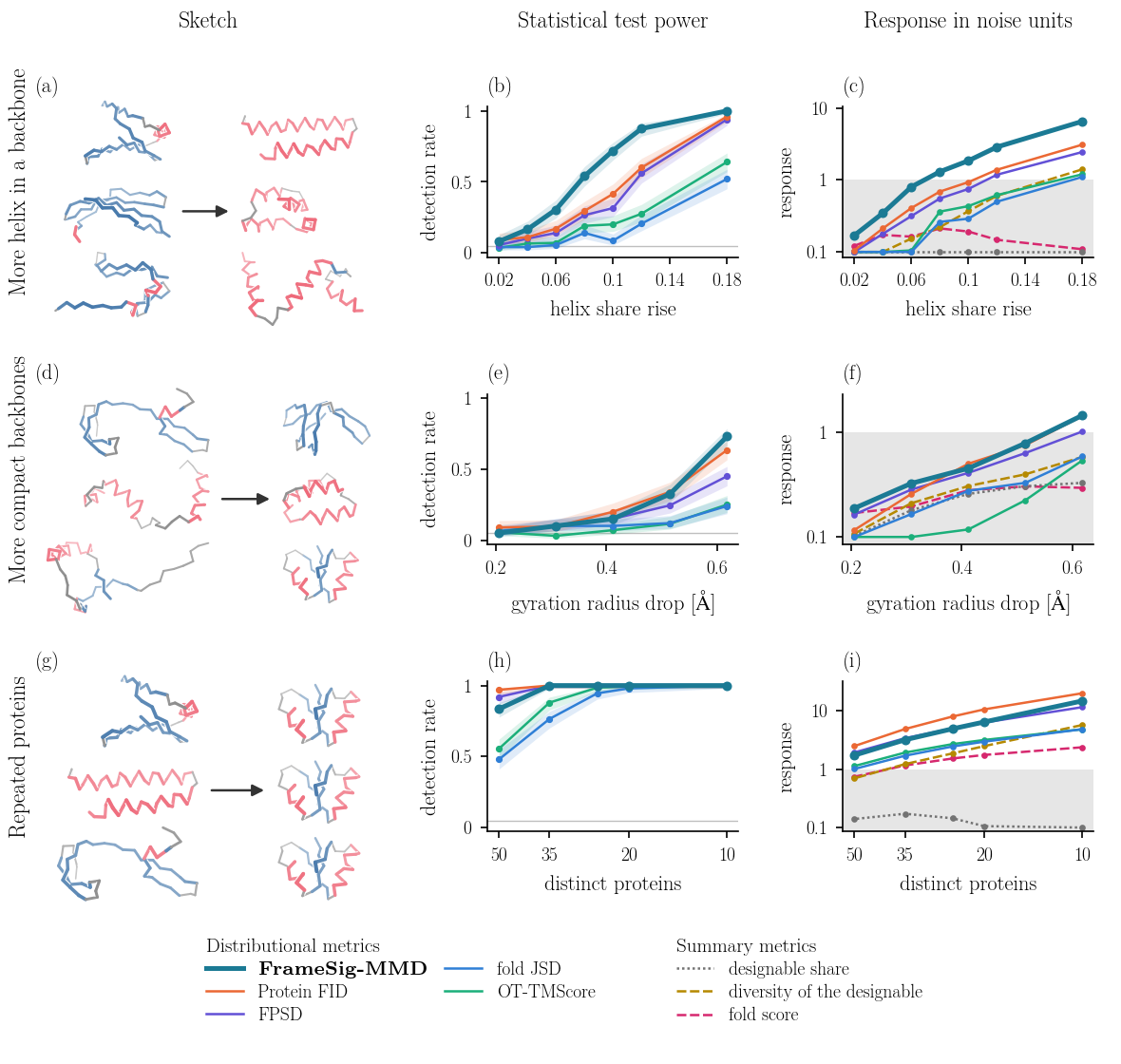}
  \caption{\textbf{Set composition.} Perturbations of the set composition, one per row.
  (a, d, g) Three chains of a set of PDB backbones (left) and of the perturbed set (right), with helices in red, strands in blue and coil in grey.
  (b, e, h) Test power of each distributional metric, as its detection rate against the strength of the perturbation, with 95\% intervals, and the $5\%$ false positive rate in grey.
  (c, f, i) Response of each metric, where the grey band marks a change within the metric's noise.}
  \label{fig:set_composition}
\end{figure}

We first change the composition of a set, where every backbone stays as it is in the PDB and only the choice of backbones in the perturbed set changes.
In the first row of \cref{fig:set_composition}, we draw the perturbed set with weights that favour backbones with a higher helix share, chosen so that the mean helix share of the set rises by a given amount.
This imitates the lower coil share and longer helices of the modified sets in \cref{sec:case_study}.
In the second row, we instead favour more compact backbones, i.e. backbones with a smaller radius of gyration, while keeping the mean helix share and the mean length of the set the same.
We do this to see whether a metric responds to the shape of the fold beyond its secondary structure.
In the third row, we build the set from a smaller number of distinct proteins, each repeated several times, which imitates the collapse of the modified sets onto a few clusters.
We add a small torsion noise of $1^\circ$ to every copy so that no two backbones in a set are identical, and add the same noise to the unperturbed sets.

FrameSig-MMD detects the rise in the helix share at smaller strengths than the other metrics, is level with Protein FID on compactness, and is slightly behind Protein FID and FPSD on repeated proteins (panels (b), (e) and (h)).
As expected from \cref{sec:case_study}, the designable share is unaffected by any of these changes in the composition of the set (panels (c), (f) and (i)).

\begin{figure}[t]
  \centering
  \includegraphics[width=\textwidth]{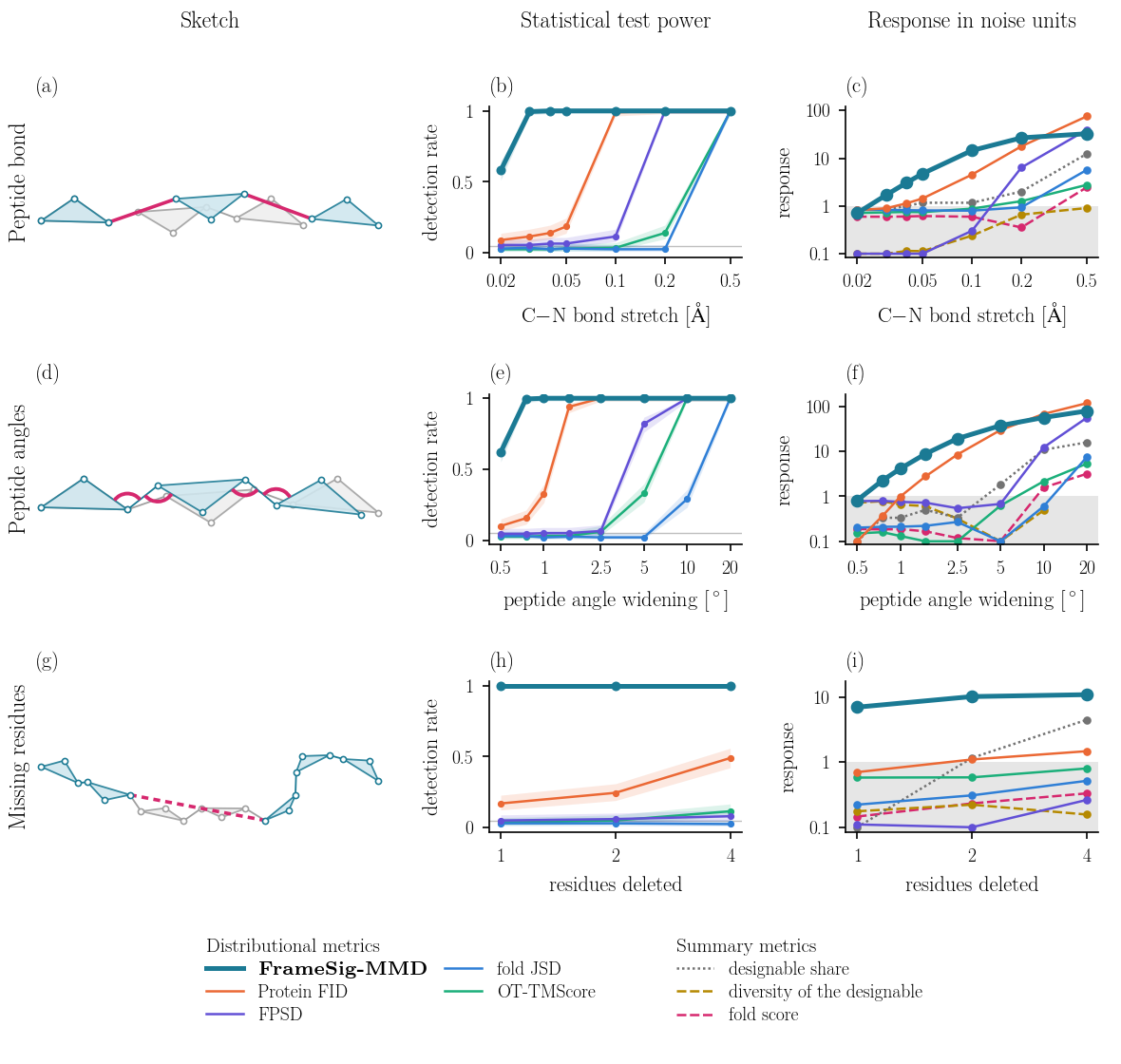}
  \caption{\textbf{Backbone defects.} Perturbations that break the backbone geometry, one per row, with panels as in \cref{fig:set_composition}.
  (a, d, g) A few residues before (grey) and after (colour) the perturbation, with the changed bonds, angles or missing stretch in pink.
  The response of every metric is computed on a single test pair per strength.}
  \label{fig:backbone_defects}
\end{figure}

We then introduce defects in the geometry of single backbones, applied to every backbone of the perturbed set.
In the first row of \cref{fig:backbone_defects}, we lengthen every peptide bond by a given amount.
In the second row, we widen the two bond angles at every peptide bond by a given amount.
In the third row, we delete a run of consecutive residues at a random position of every chain, which leaves a gap in the backbone.
The PDB backbones have none of these defects, since their bond lengths and angles vary little (\cref{sec:backbone_geometry}) and we exclude chains with missing residues.

FrameSig-MMD detects all three defects at smaller strengths than any other metric (panels (b), (e) and (h)).
Protein FID follows at larger strengths on the peptide bond and the peptide angles, and detects at most half of the pairs with missing residues.
The metrics that read only the $\mathrm{C}\alpha$ atoms respond later or, for missing residues, not at all.
This sensitivity of FrameSig-MMD comes from the whitening of \cref{sec:se3-inner-products}, without which it does not detect these defects (\cref{tab:kernel_hyperparameters}).
The designable share responds only at strengths where FrameSig-MMD already detects every pair (panels (c), (f) and (i)).

\begin{figure}[t]
  \centering
  \includegraphics[width=\textwidth]{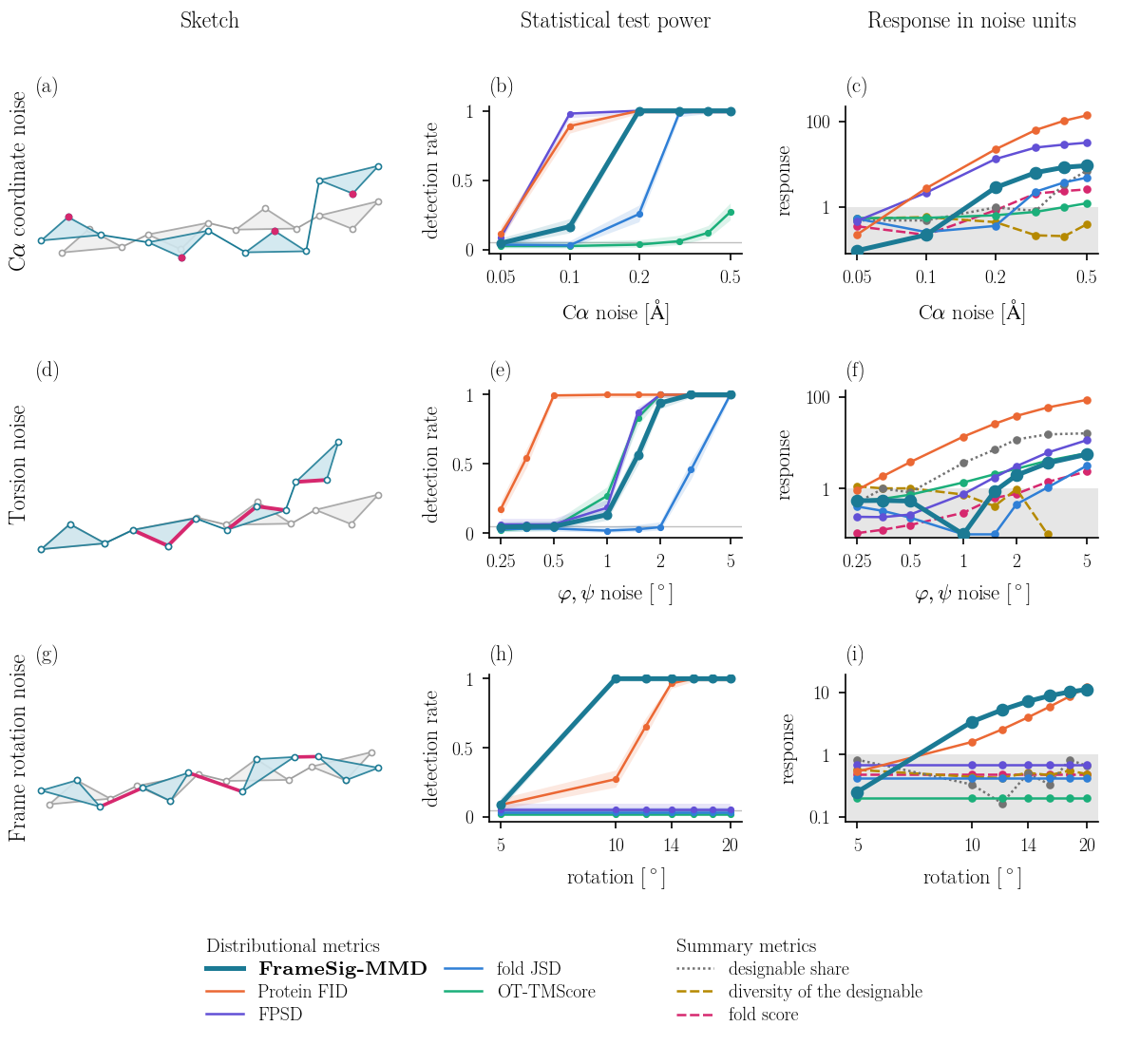}
  \caption{\textbf{Residue-level noise.} Perturbations that add noise independently at every residue, one per row, with panels as in \cref{fig:backbone_defects}.}
  \label{fig:more_noise}
\end{figure}

Finally, we add noise independently to every residue of every backbone in the perturbed set.
In the first row of \cref{fig:more_noise}, we add Gaussian noise to the $\mathrm{C}\alpha$ positions and keep the orientation of every frame, similarly to the coordinate noise with which Protein FID and the fold score were tested \citep{faltings2025protein,geffner2025proteina}.
In the second row, we add Gaussian noise to the torsion angles $\varphi$ and $\psi$, which keeps the bond lengths and angles and changes the overall shape of the backbone.
In the third row, we rotate every frame about its $\mathrm{C}\alpha$ atom by a given angle about a random axis, which moves no $\mathrm{C}\alpha$ atom.

Protein FID detects the noise on the $\mathrm{C}\alpha$ positions and on the torsion angles at smaller strengths than FrameSig-MMD, and so does FPSD on the $\mathrm{C}\alpha$ positions (panels (b) and (e)).
On the torsion angles FrameSig-MMD is also slightly behind FPSD and OT-TMScore.
The frame rotation is detected first by FrameSig-MMD and at larger rotations by Protein FID, while FPSD, fold JSD and OT-TMScore cannot detect it at all, since they read only the $\mathrm{C}\alpha$ atoms (panel (h)).
The designable share responds to the torsion noise, at smaller strengths than FrameSig-MMD, but not to the frame rotation over the range shown.

\Cref{fig:confusion} in \cref{appendix:confusion} shows the confusion matrices of FrameSig-MMD, Protein FID and FPSD for each perturbation, at the weakest strength at which one of the distributional metrics detects at least $0.8$ of the pairs.
The false positive rate of every test stays between $4\%$ and $8\%$, close to the $5\%$ set by the threshold.
The figure also includes a control perturbation, in which we narrow the range of chain lengths in a set, as happens when all chains are generated with the same length, and no distributional metric detects it.

FrameSig-MMD therefore responds to every perturbation above, both to the defects in single backbones and to the changes in the composition of a set, as required in \cref{sec:requirements}.
Protein FID is the only other metric that responds to all of them.
As expected, once the response of either metric leaves the grey band, it rises with the strength of the perturbation in every panel.
FrameSig-MMD is more sensitive to the backbone defects, the frame rotation and the helix share, while Protein FID is more sensitive to repeated proteins and to noise on the $\mathrm{C}\alpha$ positions and the torsion angles, so the two metrics complement each other.
The metrics that read only the $\mathrm{C}\alpha$ atoms do not detect the frame rotation or the missing residues, and detect the other two defects only at much larger strengths.

\subsection{Speed}\label{sec:kernel_speed}

\begin{figure}[t]
  \centering
  \includegraphics[width=0.75\textwidth]{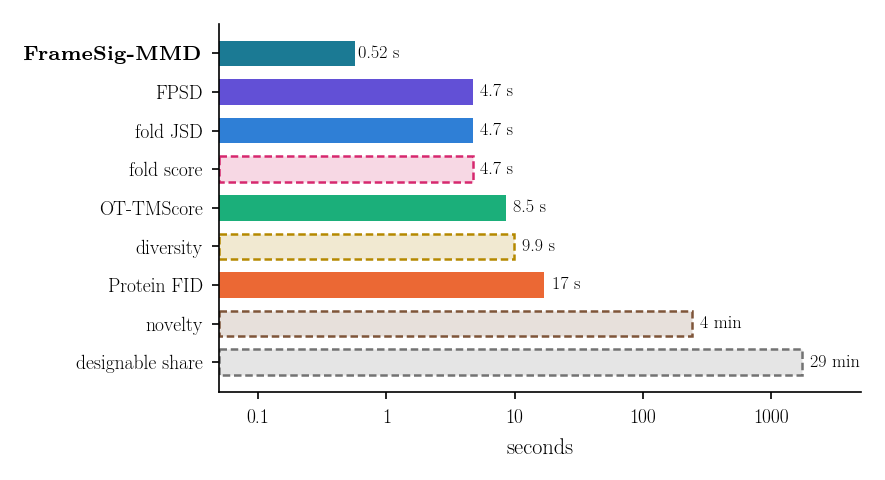}
  \caption{Time of one comparison of two sets of 100 chains with each metric, starting from the backbone coordinates and including model loading.
  Dashed bars are the summary metrics.
  FrameSig-MMD and the networks run on one RTX 4070 Ti GPU and the alignments on 16 CPU processes, and the novelty includes building the Foldseek database of the training chains once.}
  \label{fig:kernel_speed}
\end{figure}

We now compare how long each metric takes to evaluate.
\Cref{fig:kernel_speed} shows the time of one comparison of two sets of 100 chains with each metric, starting from the backbone coordinates.
FrameSig-MMD is the fastest, about an order of magnitude faster than the next metric and more than three orders of magnitude faster than the designable share.
The other metrics are slower because they either pass every backbone through a trained network or align the structures pair by pair.
Protein FID, FPSD, fold JSD and the fold score use ESM3 or GearNet, and the designable share uses both ProteinMPNN and ESMFold.
OT-TMScore, the diversity and the novelty align structures with TM-align \citep{zhang2005tm} or Foldseek \citep{kempen2023fast}.
The designable share also samples sequences, so its value changes from one run to the next, while FrameSig-MMD has no trained weights and returns the same value on every run.

\subsection{Properties of the distributional metrics}\label{sec:framesig_properties}

\Cref{tab:metric_properties} summarises how each of the distributional metrics meets the theoretical requirements of \cref{sec:requirements}.

\begin{table}[t]
  \centering
  \caption{Properties of each distributional metric $D$, which embeds every backbone by a feature map $\Phi$ and compares the two resulting distributions of features.
  Here $a\simeq b$ means that two backbones are equal up to a rigid motion, $\Phi$ is injective when $\Phi(a)=\Phi(b)$ implies $a\simeq b$, and $P$ and $Q$ are the two distributions of backbones, taken up to $\simeq$.
  The estimate $\hat D_m$ of $D$ is computed from two sets of $m$ backbones.}
  \label{tab:metric_properties}
  \small
  \setlength{\tabcolsep}{2pt}
  \renewcommand{\arraystretch}{1.1}
  \begin{tabular}{@{}>{\raggedright\arraybackslash}p{2.55cm} >{\raggedright\arraybackslash}p{3.0cm} >{\raggedright\arraybackslash}p{2.3cm} >{\centering\arraybackslash}p{1.4cm} >{\centering\arraybackslash}p{1.25cm} >{\centering\arraybackslash}p{1.25cm} >{\centering\arraybackslash}p{1.8cm} >{\centering\arraybackslash}p{1.25cm}@{}}
    \toprule
      & \multicolumn{2}{c}{Definition} & \multicolumn{5}{c}{Properties} \\
    \cmidrule(lr){2-3} \cmidrule(lr){4-8}
    Metric & Feature map $\Phi$ & Discrepancy
      & $\Phi$ injective & $D=0$ if $P=Q$ & $D=0$ only if $P=Q$ & Unbiased \newline \mbox{$\mathbb E[\hat D_m]=D$} & No trained network \\
    \midrule
    FrameSig-MMD
      & signature
      & MMD
      & \checkmark & \checkmark & \checkmark & \checkmark & \checkmark \\
    \addlinespace[0.5em]
    Protein FID
      & 32 leading principal components of ESM3 embeddings averaged over residues
      & Fr\'echet distance
      & $\times$ & \checkmark & $\times$ & $\times$ & $\times$ \\
    \addlinespace[0.5em]
    FPSD
      & GearNet features, from the C$\alpha$ atoms
      & Fr\'echet distance
      & $\times$ & \checkmark & $\times$ & $\times$ & $\times$ \\
    \addlinespace[0.5em]
    fold JSD
      & predicted CATH fold class, from the C$\alpha$ atoms
      & Jensen--Shannon divergence
      & $\times$ & \checkmark & $\times$ & $\times$ & $\times$ \\
    \addlinespace[0.5em]
    OT-TMScore
      & C$\alpha$ coordinates
      & optimal transport with TM-score cost
      & $\times$ & \checkmark & $\times$ & $\times$ & \checkmark \\
    \bottomrule
  \end{tabular}
\end{table}

\section{Evaluating backbone models}\label{sec:model_evaluation}

\begin{figure}[t]
  \centering
  \includegraphics[width=0.73\textwidth]{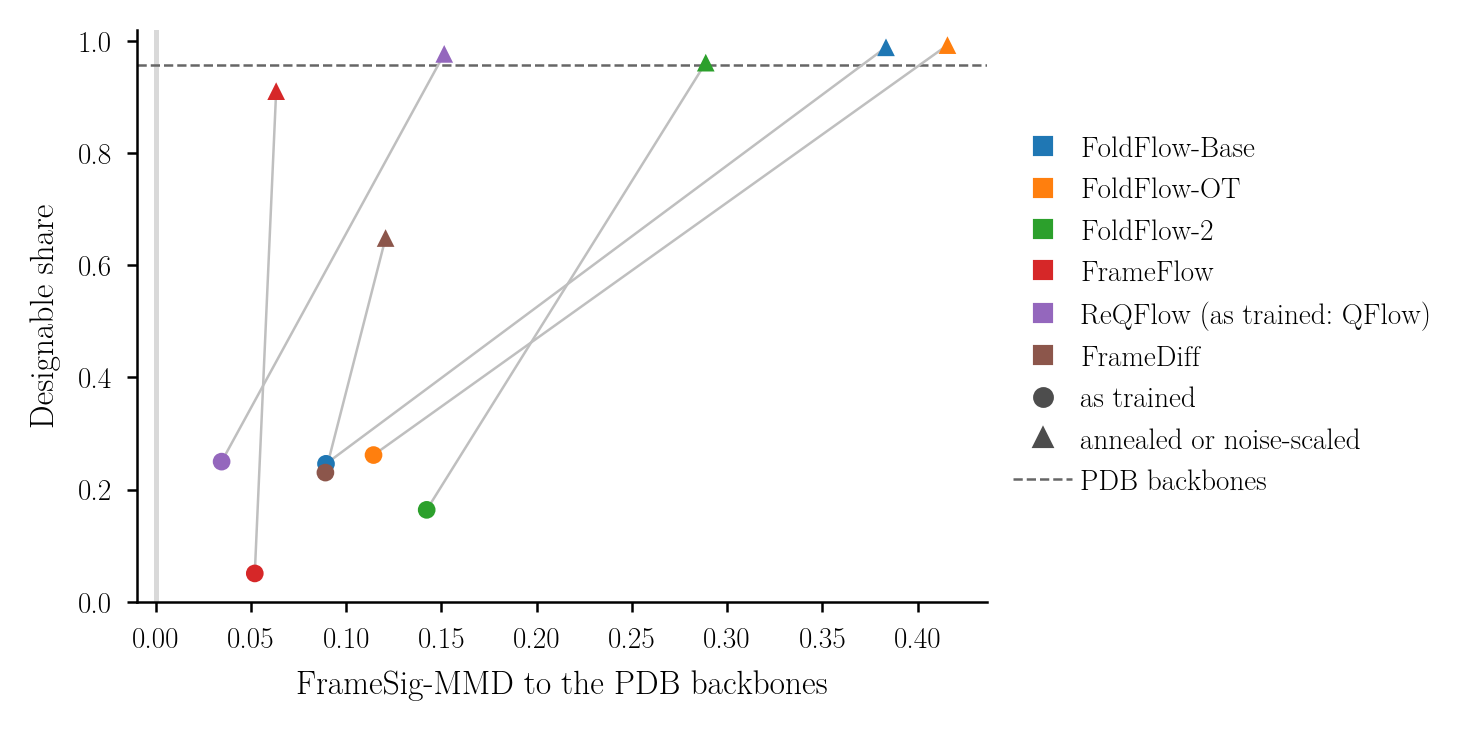}
  \caption{Designable share and FrameSig-MMD to the PDB backbones of the sets of \cref{tab:model-sets}.
  The grey strip is the 5th to 95th percentile of the FrameSig-MMD between two draws of the PDB backbones, 256 against the other 273, and the dashed line their designable share.}
  \label{fig:model-designability}
\end{figure}

We now use FrameSig-MMD to measure how far the generated sets of \cref{sec:case_study} are from the PDB backbones, with the kernel settings of \cref{sec:kernel_evaluation_setup}.
We compare the six models trained on the PDB, and leave out Genie 2, Proteina and La-Proteina, which are trained on the AlphaFold database.
Recall that the PDB backbones are similar but not identical to the training data of each model (\cref{sec:case_study}), so small differences in the MMD between models should be interpreted with care.
The generated chains all have 100 residues while the PDB backbones have 80 to 120, which does not affect the comparison, since FrameSig-MMD does not detect a narrower range of lengths (\cref{sec:kernel_perturbations}).
The PDB backbones of 96 to 104 residues alone also have a FrameSig-MMD to the remaining PDB backbones within the range of random subsets of the same size.
\Cref{tab:model-sets} reports the FrameSig-MMD of each set to the PDB backbones, and of each modified set to the set as trained of the same model, together with its designable share and diversity, and \cref{fig:model-designability} plots the designable share against the FrameSig-MMD.

Every set, modified or as trained, is far outside the range of the FrameSig-MMD between two draws of the PDB backbones, which is $-0.001$ to $0.002$ (5th to 95th percentile, 256 chains against the other 273).
ReQFlow is already trained on annealed samples of QFlow and cannot be sampled as trained like the other models, so we take QFlow as its set as trained, and for ReQFlow the modification includes this retraining.
Among the sets as trained, QFlow is the closest to the PDB backbones and FoldFlow-2 the furthest.
Since the FrameSig-MMD responds both to the composition of a set and to the geometry of its single backbones, such as their bond lengths and angles (\cref{sec:kernel_perturbations}), we check whether this distance comes from the bond geometry by recomputing it with the standardised inner product of \cref{tab:kernel_hyperparameters}, which does not detect the defects in the peptide bond and angles.
Every set remains far outside the range of two draws of the PDB backbones (\cref{tab:model-sets-scaling}), so the distance does not come only from the bond geometry of the generated backbones, although the ranking of the sets as trained changes.
The sampling modification increases the designable share of every model.
It also changes the distribution of every model.
The FrameSig-MMD between the modified set and the set as trained is far above the range obtained by exchanging chains between the two sets, whose 95th percentile is below $0.006$ for every model, and none of 9999 such exchanges reaches it for any model.
For most models the modified set is also further from the PDB backbones than the set as trained, so the gain in designability comes with a larger distance from the PDB backbones.
FrameFlow is the exception.
Its two sets are at least as far from each other as either is from the PDB backbones, while their distances to the PDB backbones differ by less than the bootstrap intervals of \cref{tab:model-sets}.
The same holds with the standardised inner product.
A set with many undesignable backbones can therefore be closer to the PDB backbones than a designable set dominated by a few regular shapes.
This agrees with the shift towards a few regular shapes observed in \cref{sec:case_study} and in the literature discussed there.
The diversity of the designable chains also worsens with the modification for every model except FrameDiff, in agreement with the cluster counts of \cref{sec:case_study}.
The FrameSig-MMD to the PDB backbones increases several times for FoldFlow-Base, FoldFlow-OT and ReQFlow, and FoldFlow-Base and FoldFlow-OT are also the models whose modified sets are the most concentrated in a single cluster (\cref{fig:case-study-clusters}).
For FrameDiff the increase is considerably smaller.

The modified sets of FoldFlow-Base and FoldFlow-OT are the most designable and the furthest from the PDB backbones, while the modified set of FrameFlow is almost as designable and closer to the PDB backbones than most of the sets as trained.
Four of the modified sets are at least as designable as the PDB backbones themselves, whose designable share is 0.96, so the designable share cannot distinguish them from real backbones, while their FrameSig-MMD is large.

\begin{table}[t]
  \caption{FrameSig-MMD of 256 generated backbones of 100 residues per model, with and without the sampling modification, to the PDB backbones and to each other, with their designable share and diversity (mean pairwise TM-score of the designable chains).
  Each entry is given with its 95\% bootstrap interval over 1000 resamples of the generated chains and, for the FrameSig-MMD to the PDB backbones, of the PDB backbones.
  The best value in each block is in bold and the second best underlined, where lower is better for the FrameSig-MMD to the PDB backbones and for diversity.
  ReQFlow is already trained on annealed samples of QFlow and cannot be sampled as trained, so QFlow serves as its set as trained, and the FrameSig-MMD of ReQFlow to its set as trained is its distance to QFlow.}
  \label{tab:model-sets}
  \centering
  \small
  \begin{tabular}{lrrrr}
    \toprule
     & \multicolumn{2}{c}{FrameSig-MMD} & & \\
    \cmidrule(lr){2-3}
     & to PDB & to as trained & Designable share & Diversity \\
    \midrule
    \multicolumn{5}{l}{\emph{Annealed or noise-scaled}} \\
    \quad FoldFlow-Base & 0.383 $\pm$ 0.024 & 0.304 $\pm$ 0.027 & \textbf{0.99} $\pm$ 0.01 & 0.50 $\pm$ 0.01 \\
    \quad FoldFlow-OT & 0.416 $\pm$ 0.035 & 0.396 $\pm$ 0.039 & \textbf{0.99} $\pm$ 0.01 & 0.45 $\pm$ 0.01 \\
    \quad FoldFlow-2 & 0.289 $\pm$ 0.032 & 0.184 $\pm$ 0.023 & 0.96 $\pm$ 0.02 & 0.41 $\pm$ 0.01 \\
    \quad FrameFlow & \textbf{0.063} $\pm$ 0.013 & 0.083 $\pm$ 0.016 & 0.91 $\pm$ 0.04 & \textbf{0.36} $\pm$ 0.01 \\
    \quad ReQFlow & 0.151 $\pm$ 0.015 & 0.116 $\pm$ 0.019 & \underline{0.98} $\pm$ 0.02 & 0.41 $\pm$ 0.01 \\
    \quad FrameDiff & \underline{0.121} $\pm$ 0.021 & 0.033 $\pm$ 0.012 & 0.65 $\pm$ 0.06 & \underline{0.38} $\pm$ 0.01 \\
    \midrule
    \multicolumn{5}{l}{\emph{As trained}} \\
    \quad FoldFlow-Base & 0.089 $\pm$ 0.016 & -- & \underline{0.25} $\pm$ 0.05 & 0.36 $\pm$ 0.01 \\
    \quad FoldFlow-OT & 0.114 $\pm$ 0.008 & -- & \textbf{0.26} $\pm$ 0.06 & \textbf{0.33} $\pm$ 0.01 \\
    \quad FoldFlow-2 & 0.142 $\pm$ 0.014 & -- & 0.16 $\pm$ 0.05 & \underline{0.34} $\pm$ 0.01 \\
    \quad FrameFlow & \underline{0.052} $\pm$ 0.008 & -- & 0.05 $\pm$ 0.03 & \textbf{0.33} $\pm$ 0.02 \\
    \quad QFlow & \textbf{0.035} $\pm$ 0.005 & -- & \underline{0.25} $\pm$ 0.05 & \textbf{0.33} $\pm$ 0.01 \\
    \quad FrameDiff & 0.089 $\pm$ 0.013 & -- & 0.23 $\pm$ 0.05 & 0.39 $\pm$ 0.03 \\
    \bottomrule
  \end{tabular}
\end{table}

\FloatBarrier
\section{Conclusion and limitations}\label{sec:protein_conclusion}

In this paper we proposed a distributional metric for protein backbones, FrameSig-MMD, the MMD of a signature kernel on Lie-group-valued paths.
The metric is invariant under rigid motions by construction, does not depend on a trained network, has an unbiased estimator and is an order of magnitude faster to evaluate than the existing distributional metrics.
On perturbations of real backbones, it detects both defects in the geometry of single backbones and changes in the composition of a set, and complements Protein FID, which is more sensitive to repeated proteins and to noise on the coordinates.
We used the metric to study the modified equations from which backbone models are commonly sampled to reach a high designability.
For all six models trained on the PDB, the modification shifts the generated distribution, and the resulting change in its distance to the PDB backbones depends strongly on the model, which designability and diversity do not fully capture.

The results of this paper should be read with the following limitations in mind.
We tested FrameSig-MMD only on backbones of 80 to 120 residues, and its behaviour on longer chains remains to be studied.
Our analysis of the sampling modifications in \cref{sec:case_study} is exploratory, covers nine models at one chain length, and is by no means exhaustive.
Nonetheless, measuring this effect with a distributional metric is crucial to get the full picture of the sample quality of backbone models, since the designable share does not register it.
The comparison of the models in \cref{sec:model_evaluation} is also at one chain length, and the PDB backbones it uses as a reference are similar but not identical to the training data of each model.

\clearpage
\section*{Acknowledgements}
Barbora Barancikova is supported by UK Research and Innovation [UKRI Centre for Doctoral Training in AI for Healthcare grant number EP/S023283/1].

\bibliographystyle{plainnat}
\bibliography{references}

\clearpage
\appendix
\section{Protein backbones}\label{app:backbone_geometry}

\subsection{Backbone geometry}\label{sec:backbone_geometry}

Proteins are long chain-like molecules built from twenty kinds of building blocks called amino acids.
Interactions between the amino acids in the chain, which depend on properties such as their charge, whether they are compatible with water and how their shapes fit together, make the chain fold into a specific 3D shape.
Each amino acid in the chain is called a residue, and all residues share the same repeating group of tightly bonded atoms, to which the parts that distinguish the amino acids are attached.
Tracing this group along the chain gives the ``skeleton'' of the 3D shape, called the backbone.
Understanding, manipulating and synthetically constructing the 3D shape of a protein, described by its backbone or otherwise, is central to many biomedical fields.
From datasets of real proteins whose 3D shapes have been determined experimentally, a field of machine learning has therefore emerged that learns from these shapes to generate new ones.

Protein chains recorded in the Protein Data Bank (PDB) \citep{bank1971protein, berman2000protein}, the archive of experimentally determined macromolecular structures, most commonly have a residue count between 100 and 300 \citep{jasmin2023geometrically}.
Multi-chain assemblies can have tens of thousands of residues \citep{jin2015pdb}.
Each residue contains three backbone atoms, a nitrogen $\mathrm{N}_n$, an $\alpha$ carbon $\mathrm{C}\alpha_n$ and a carbonyl carbon $\mathrm{C}_n$, which form the skeleton of the protein.
A carbonyl oxygen  $\mathrm{O}_n$ is attached to each $\mathrm{C}_n$, and a side chain is attached to each $\mathrm{C}\alpha_n$, establishing which of the twenty amino acids the residue is.
In this work, we are interested in the 3D shape of the repeated sequence $(\ldots\mathrm{N}_n,\mathrm{C}\alpha_n,\mathrm{C}_n,\mathrm{N}_{n+1}\ldots)$ drawn in \cref{fig:backbone-frames}(a).

The location of backbone atoms of an $N$ residue chain can therefore be expressed through $9N$ Cartesian coordinates, so a protein of typical length appears to live in a space of dimension close to two thousand, motivating alternative representations to simplify the modelling problem.
In fact, bond lengths along the backbone vary little between residues and are usually assumed to have the standard values from \citet{engh1991accurate, engh2006structure}, measured in small-molecule crystal structures.
Bond angles (i.e., the angle at an atom between two of its bonds) are also often assumed to be fixed.
An exception is the angle $\tau$ at $\mathrm{N}_n\text{--}\mathrm{C}\alpha_n\text{--}\mathrm{C}_n$, which sits near $110^\circ$ but can take on larger values under strain \citep{karplus1996experimentally}.
For many modelling problems, it is reasonable to assume the three atoms $\mathrm{N}_n,\mathrm{C}\alpha_n,\mathrm{C}_n$ of a single residue form a rigid triangle whose shape is the same at every position along the chain.
These are the shaded triangles in \cref{fig:backbone-frames}(a).
The arrangement of these triangles in space then determines the shape of the protein backbone and can be described through torsion angles.
 
A torsion angle is the rotation angle about a bond.
A torsion angle of four bonded atoms is read by looking down the central bond and measuring the clockwise rotation from the near outer bond to the far one \citep{richardson1981anatomy}.
Not all bonds rotate freely, and whether a bond can rotate depends on its physicochemical properties.
Each backbone residue has two rotatable bonds, $\mathrm{N}_n\text{--}\mathrm{C}\alpha_n$ and $\mathrm{C}\alpha_n\text{--}\mathrm{C}_n$, with torsion angles
\[
    \varphi_n:
    \mathrm{C}_{n-1}\text{--}\mathrm{N}_n\text{--}\mathrm{C}\alpha_n\text{--}\mathrm{C}_n,
    \qquad
    \psi_n:
    \mathrm{N}_n\text{--}\mathrm{C}\alpha_n\text{--}\mathrm{C}_n\text{--}\mathrm{N}_{n+1},
\]
as visualised in \cref{fig:backbone-frames}(a).
Rotating about $\mathrm{N}\text{--}\mathrm{C}\alpha$ by $\varphi_n$ or about $\mathrm{C}\alpha\text{--}\mathrm{C}$ by $\psi_n$ leaves the residue triangle intact and displaces the next triangle relative to the current one.
The bond joining $\mathrm{C}_n$ to $\mathrm{N}_{n+1}$, known as the peptide bond, does not rotate because of its partial double bond character.
Its torsion angle $\omega_n$ almost always takes values close to $180^\circ$, the exception being the bond preceding a proline, one of the twenty amino acids, where it can also be close to $0^\circ$.
Either way, it holds $\mathrm{C}\alpha_n$, $\mathrm{C}_n$, $\mathrm{O}_n$, $\mathrm{N}_{n+1}$ and $\mathrm{C}\alpha_{n+1}$ in one plane.
For $\omega_n$ close to $180^\circ$, the distance between consecutive $\mathrm{C}\alpha$ atoms is therefore a constant independent of the chain's conformation, known to be approximately $3.8\,\text{\AA}$.
One \aa ngstr\"om ($\text{\AA}$) is $0.1$ nanometres, the usual unit of length for atomic scale structure.

Protein backbones are therefore far more constrained objects than their $9N$ coordinates suggest.
The exact number of degrees of freedom depends on how many idealising assumptions one is willing to make, since almost all of the geometrical properties are only approximately constant in nature.
In this work we use representations that treat the residue triangles as rigid.
The generative models of \cref{sec:backbone_models} do the same, since they represent each training chain by its frames and rebuild the backbone atoms of a sample from the idealised triangle placed by each frame \citep{jumper2021highly, yim2023se}.

\subsection{Secondary and tertiary structure}\label{app:secondary_structure}

\begin{figure}[t]
    \centering
    \includegraphics[width=0.5\textwidth]{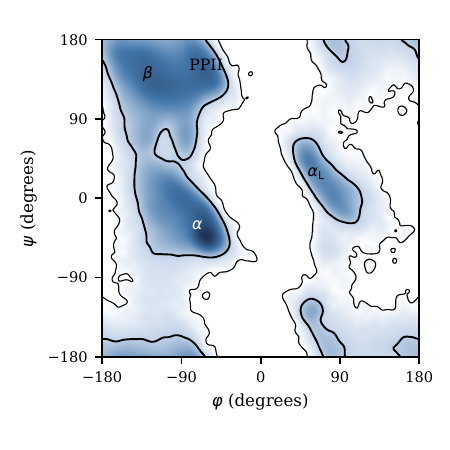}
    \caption{%
        Ramachandran plot computed from $615{,}300$ residues of $4{,}428$ chains from the PDB, refined at $1.8\,\text{\AA}$ or better, one chain per cluster of sequences with at least $30\%$ identity.
        Contours enclose $98\%$ and $99.95\%$ of the residues.
        The labelled regions are the right-handed $\alpha$ conformation, the extended $\beta$ conformation, polyproline II, and the left-handed $\alpha$ conformation.
    }
    \label{fig:ramachandran}
\end{figure}

Not every combination of torsion angles $\varphi_n$ and $\psi_n$ is physically possible.
Atoms take up space, and turning $\varphi_n$ or $\psi_n$ moves all atoms attached on one side of the bond relative to the other.
There are physical limits to how close non-bonded atoms can be to each other, which exclude much of the square of possible angle value combinations $[-180^\circ,180^\circ]^2$.
\Cref{fig:ramachandran} shows a density plot of $\varphi$ against $\psi$ for $615{,}300$ residues of existing protein chains refined at $1.8\,\text{\AA}$ or better, and how it divides the possibility square into distinct density regions.
This is the Ramachandran plot \citep{ramachandran1963stereochemistry}.
Almost all the density concentrates in two regions in the left half of the plot.
This is partly because backbone subsets often fold into chains with repeating nearly constant $(\varphi,\psi)$.
These form the secondary structure of the backbone, and they are held together by hydrogen bonds, weak directional attractions between parts of the backbone.

Residues in the lower left region of \cref{fig:ramachandran} are in the right-handed $\alpha$ conformation, and a repeating chain of them forms the $\alpha$ helix shown in \cref{fig:backbone-frames}(c), whose hydrogen bonds join residues a few positions apart.
Residues in the upper left region are in the $\beta$ conformation, and a repeating sequence of them forms a $\beta$ strand, in which the chain is almost straight.
A strand forms hydrogen bonds with other strands, which need not be adjacent in the sequence and can run in either direction, forming a $\beta$ sheet \citep{pauling1951pleated}.
Less common conformations include the $3_{10}$ and $\pi$ helices, which differ from the $\alpha$ helix in the spacing of their hydrogen bonds, and left-handed helices, which twist in the counterclockwise direction.

The chain regions with no repeating $\varphi,\psi$ pattern form loops \citep{richardson1981anatomy, jacobsen2023introduction}.
The most common of these are tight turns, which reverse the chain within four residues \citep{venkatachalam1968stereochemical,richardson1981anatomy}.
Loops are less regular than helices and strands and lie mostly on the surface, where they are solvent exposed and often flexible \citep{jacobsen2023introduction}.
A protein structure is a mixture of helices, strands and loops.
Their arrangement in space is called the tertiary structure \citep{jacobsen2023introduction}.
The quaternary structure is the arrangement of two or more proteins bound together in a complex, and the biological purpose of a protein often appears at that level \citep{jacobsen2023introduction}.

\subsection{Distances between backbones, diversity and novelty}\label{app:metrics}

We define two standard ways to measure the distance between two backbones, by aligning them to account for the rotation and translation invariance requirement.
For the $\mathrm C\alpha$ positions $x_1,\dots,x_N$ and $y_1,\dots,y_N$ of two backbones of the same length, the root mean square deviation (RMSD) after alignment is
\[
    \mathrm{RMSD}(x,y)=\min_{R\in\mathrm{SO}(3),\,b\in\mathbb R^3}\sqrt{\frac1N\sum_{n=1}^N\|Rx_n+b-y_n\|^2}.
\]
The TM-score provides a more lenient alignment alternative which also supports backbones of different lengths \citep{zhang2004scoring, zhang2005tm}.
For backbones that may differ in length, with $N$ the number of residues of $x$, the TM-score is
\[
    \mathrm{TM}(x,y)=\max_{R,\,b,\,\mathcal A}\;\frac1N\sum_{(n,m)\in\mathcal A}\frac{1}{1+\bigl(\|Rx_n+b-y_m\|/d_0(N)\bigr)^2},
\]
where $d_0(N)=1.24\,(N-15)^{1/3}-1.8$ is a length in $\text{\AA}$.
The maximum is over the rigid motions $(R,b)$ and over the alignments $\mathcal A$, which are sets of pairs $(n,m)$ matching residues one to one and in the order of the chains \citep{zhang2005tm}.
The TM-score is at most $1$, with equality for identical backbones, and it is not symmetric in $x$ and $y$, since it is normalised by $N$.

Every metric below that compares two backbones with one of these distances therefore solves an alignment optimisation problem for each pair of backbones.
TM-align \citep{zhang2005tm} solves it for the TM-score heuristically.
Foldseek \citep{kempen2023fast} speeds this up by prefiltering the pairs with a structural alphabet learned by a neural network and by a faster, modified implementation of TM-align.

Diversity is measured as the mean pairwise TM-score of the designable samples, which is lower the more diverse they are.
It is also sometimes measured as the number of clusters the designable samples fall into at a TM-score threshold, divided by their number \citep{geffner2025proteina}.
Novelty is the highest TM-score of a designable sample to any chain of a reference set, averaged over the samples, so that lower values mean more novel samples \citep{geffner2025proteina}.
Both are taken over the designable samples only, to not reward samples which are not realisable as proteins.

\FloatBarrier
\section{Analysis of the sampling modifications}\label{app:case_study}\label{sec:case_study}

\subsection{Sampling modifications in the literature}\label{app:literature}

Sampling at a reduced noise scale appears in RFdiffusion \citep{watson2023de} and Chroma \citep{ingraham2023illuminating}.
RFdiffusion report that reducing the noise improves their design success rates at the expense of diversity, measured as the number of clusters the samples fall into.
Chroma describe low-temperature sampling as trading an increased quality of the sampled backbones for a reduced conformational diversity.
Comparing the structural statistics of their samples with the PDB, they find an overrepresentation of $\alpha$ helices in their later version, which ``seems to be a consequence of low-temperature sampling''.
FrameDiff \citep{yim2023se} report that a reduced noise scale greatly improves designability at the cost of lower diversity, and add in an appendix that their diversity remains high at lower noise scales, unlike RFdiffusion's.
FoldFlow \citep{bose2023se} then introduce the concept of inference annealing, which removes an increase in the norm of the rotation field towards the end of inference.
They settle on the constant that ``leads to designable yet diverse structures'', and their appendix ablates inference annealing on each FoldFlow variant, with designability, diversity and novelty reported both with it and without it.
FoldFlow-2 \citep{huguet2024sequence} report the same metrics for a range of scalings of the rotation field, including no annealing at all.
FrameFlow \citep{yim2023fast} train the rotation field with one schedule and sample it with another, and call this a choice of schedule, where FoldFlow call it a scaling of the field.
Genie 2 \citep{lin2024out} observe that the secondary structure of their samples is biased relative to their training set, the clustered AlphaFold database, with strands and loops underrepresented.
For the samples as trained it is ``in fact consistent with that of the clustered AFDB dataset'', so the bias appears with the noise reduction.

More recently, models such as Proteina \citep{geffner2025proteina} measure how far their samples lie from the training distribution and report it next to designability, with and without the sampling modification.
They also propose the Fr\'echet protein structure distance and the fold Jensen--Shannon divergence of \cref{sec:protein_metrics}, and report the value of a PDB reference set against their own reference as a point of comparison.

Among works which address specifically the distributional composition, \citet{faltings2025protein} sample MultiFlow with the schedule it was trained with instead of the one of its paper, where ``using the original noise schedule improves FIDs'', with more varied tertiary motifs and a lower designable share.
\citet{lu2025assessing} ask how much of protein structure space a model covers, and vary the temperature and the noise scale of four models, where the coverage of the designable samples improves for some of them and worsens for others.
\citet{stark2025protcomposer} vary the strength of the rotation schedule of MultiFlow \citep{campbell2024generative} from zero to its released value, and find its samples far more helical than PDB proteins at the released strength, where weakening it ``results in rapidly deteriorating designability''.

\subsection{Reduced noise scale}\label{app:reduced-noise}

FrameDiff and Genie 2 are diffusion models, sampled by solving the reverse SDE \citep{song2020score}, which for the rotations of FrameDiff uses the Riemannian score \citep{de2022riemannian}.
Their samplers multiply the noise of that equation by a factor $\zeta<1$ and keep the drift as trained \citep{yim2023se, lin2024out},
\[
    \begin{aligned}
        \text{SDE before:}\qquad
        &&
        dx
        &=
        \bigl[f - g^2\,\nabla_x\log p_t\bigr]dt + g\,d\bar w,
        \\
        \text{SDE after:}\qquad
        &&
        dx
        &=
        \bigl[f - g^2\,\nabla_x\log p_t\bigr]dt + \zeta\,g\,d\bar w,
    \end{aligned}
\]
with the drift $f$, the diffusion coefficient $g$ and the backward Wiener process $\bar w$.
Here time follows the diffusion convention, with the data at $t=0$ and the noise at the end of the interval, the reverse of the flow matching convention of \cref{sec:flow_matching}.
We sample FrameDiff at $\zeta=0.1$ and Genie 2 at $\zeta=0.6$, the values in their released code.

Proteina and La-Proteina are flow matching models, so the equation they are trained for is an ODE, with no noise term to scale down.
We write it in the flow matching convention of \cref{sec:flow_matching}, with the data at $t=1$.
Their samplers add to the ODE the score $s_\theta$, which the trained field determines as $s_\theta(x,t) = (t\,v_\theta(x,t)-x)/(1-t)$, weighted by a chosen function $\eta$.
They also add a noise term from a Wiener process $W$, weighted by $\eta$ and the noise scale $\gamma$ \citep{geffner2025proteina, geffner2025la},
\[
    \begin{aligned}
        \text{ODE before:}\qquad
        &&
        dx
        &=
        v_\theta(x,t)\,dt,
        \\
        \text{SDE after:}\qquad
        &&
        dx
        &=
        \bigl[v_\theta(x,t) + \eta(t)\,s_\theta(x,t)\bigr]dt
        +
        \sqrt{2\eta(t)\gamma}\,dW.
    \end{aligned}
\]
At $\gamma=1$ this equation has the same marginals as the ODE. Both models are sampled at inference time with $\gamma<1$.
Proteina uses $\eta=1/(t+0.01)$, set to zero over the last steps, and $\gamma=0.45$.
La-Proteina has its own schedules, and $\gamma=0.1$ for both the $\mathrm C\alpha$ coordinates and the latent variables.

\subsection{Setup}\label{app:setup}

We seek to understand the effect of inference annealing in FoldFlow-Base and FoldFlow-OT \citep{bose2023se}, FoldFlow-2 \citep{huguet2024sequence}, FrameFlow \citep{yim2023fast} and ReQFlow \citep{yue2025reqflow}, and the reduced noise scale in FrameDiff \citep{yim2023se}, Genie 2 \citep{lin2024out}, Proteina \citep{geffner2025proteina} and La-Proteina \citep{geffner2025la}.
For every model we draw 256 chains of 100 residues with the sampling modification and 256 more without it (from now on called \emph{as trained}) from the same prior draws, so every chain of one set has a partner in the other.
Apart from the sampling modification, every model is sampled with the settings of its released code, including the number of integration steps.
We take QFlow, the model ReQFlow was rectified from, as its set as trained, since ReQFlow is already trained on annealed samples of QFlow and so cannot be evaluated as trained like the other models.

The reference set is drawn from FoldFlow's training chains, which are PDB monomers, proteins made of a single chain, released before 20 July 2023, the day FoldFlow downloaded the PDB, with a resolution better than $5\,\text{\AA}$ and with fewer than half of their residues in coil, as assigned by DSSP \citep{kabsch1983dictionary, yim2023se}.
Among those of 80 to 120 residues with no missing residues, we take the best resolved chain of each sequence cluster at 30\% identity.
This gives 529 chains, which we call the \emph{PDB backbones} and use throughout the paper.
We note that not all of these models are trained on exactly the same dataset.
The models trained on the PDB differ in the snapshot and in the filters, and Genie 2, Proteina and La-Proteina are trained on structures from the AlphaFold database instead.
FoldFlow-2 is also trained with filtered AlphaFold2 structures in an ablation, but its main results use PDB data only \citep{huguet2024sequence}.
We therefore use the PDB backbones as a common reference, meant as a non-repetitive and representative sample of real protein backbones, which is structurally and distributionally similar but not identical to the models' training data.
The range of 80 to 120 residues is chosen so that the lengths surround the 100 residues of every generated chain, and narrowing this range moves no distributional metric (\cref{sec:kernel_perturbations}).

We include the models trained on the AlphaFold database instead of the PDB only while reporting the difference between their sets as trained and noise-scaled, and for fairness refrain from comparing their samples to the PDB backbones via distributional metrics in \cref{sec:model_evaluation}.

The last three of these models generate the locations of the $\mathrm C\alpha$ vertex of each residue triangle.
Genie 2 \citep{lin2024out} diffuses $\mathrm C\alpha$ coordinates alone, so a sample is a sequence of $\mathrm C\alpha$ positions and not of frames.
Its network still builds a frame at each residue from the neighbouring $\mathrm C\alpha$ atoms, which lets it use the same attention over frames as the models above.
Proteina \citep{geffner2025proteina} is a flow matching model on $\mathrm C\alpha$ coordinates whose transformer is not rotation equivariant, and learns this invariance from randomly rotated training structures instead.
La-Proteina \citep{geffner2025la} generates the $\mathrm C\alpha$ coordinates together with a latent vector for each residue, from which a decoder reconstructs the amino acid sequence and all the remaining atoms.
These three are trained on the AlphaFold database \citep{varadi2021alphafold}.
A distance from PDB chains therefore measures the gap between the two databases as much as the model, and we leave these three out of \cref{sec:model_evaluation} for this reason.

\begin{table}[h]
  \centering
  \caption{Settings of the backbone models used in this paper.
  QFlow enters only as the set as trained of ReQFlow.}
  \label{tab:backbone-models}
  \resizebox{\textwidth}{!}{%
\begin{tabular}{llll}
    \toprule
    Model & Generates & Training data & Sampler modification\\
    \midrule
    FrameDiff & frames & PDB & reduced noise scale\\
    FoldFlow-Base & frames & PDB & inference annealing\\
    FoldFlow-OT & frames & PDB & inference annealing\\
    FoldFlow-2 & frames & PDB & inference annealing\\
    FrameFlow & frames & PDB & inference annealing\\
    QFlow & frames, quaternion rotations & PDB & inference annealing\\
    ReQFlow & frames, quaternion rotations & PDB & inference annealing\\
    Genie 2 & $\mathrm C\alpha$ coordinates & AlphaFold database & reduced noise scale\\
    Proteina & $\mathrm C\alpha$ coordinates & AlphaFold database & reduced noise scale\\
    La-Proteina & $\mathrm C\alpha$ coordinates and latents & AlphaFold database & reduced noise scale\\
    \bottomrule
  \end{tabular}}
\end{table}

\subsection{Secondary structure and designability}\label{sec:designability}

\begin{figure}[p]
  \centering
  \includegraphics[width=\textwidth]{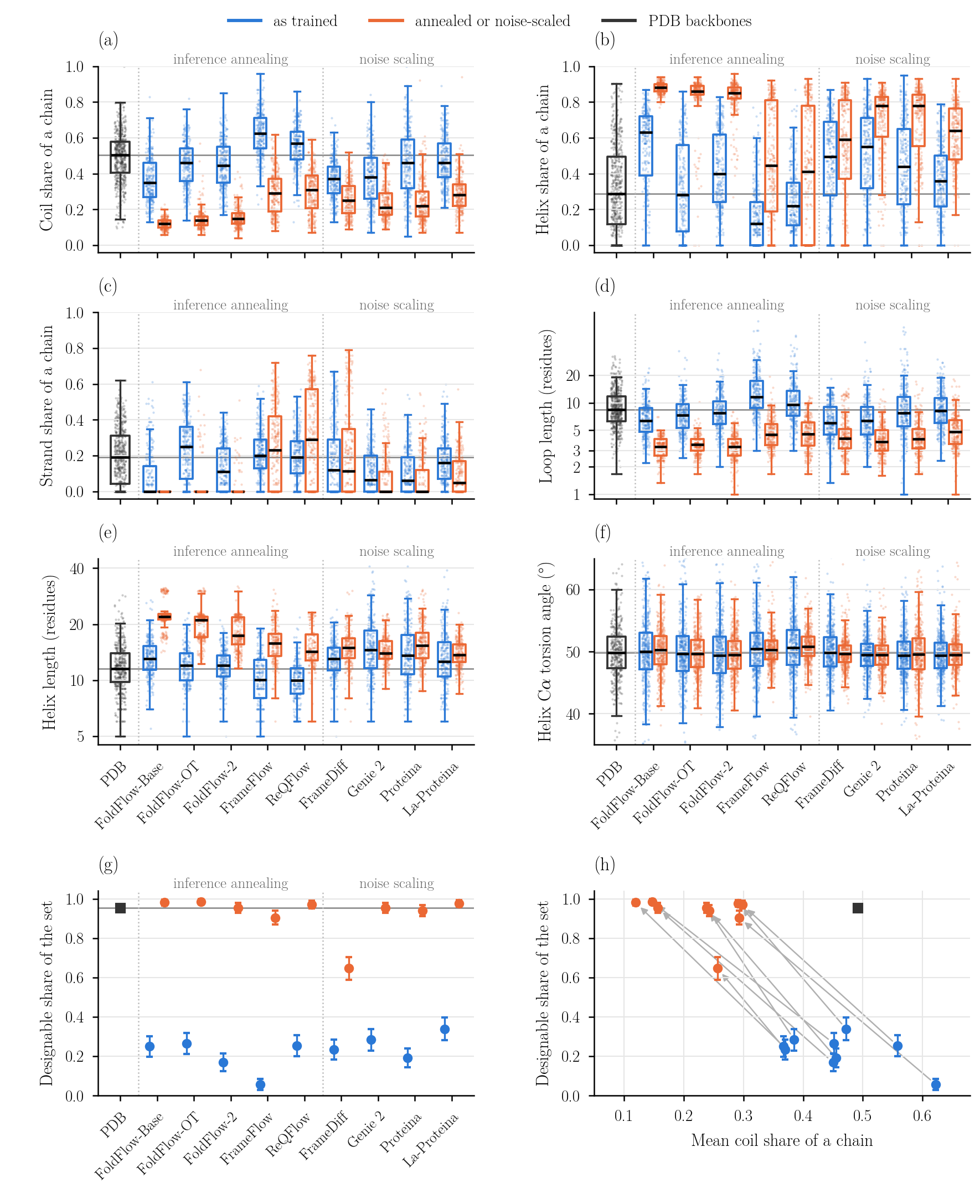}
  \caption{Descriptors of the backbones generated by each model, as trained and annealed or noise-scaled, against the PDB backbones.
  Secondary structure is assigned from the C$\alpha$ trace by P-SEA \citep{labesse1997p}.
  (a) Share of the residues of a chain that are coil (neither helix nor strand).
  (b) Share of the residues of a chain that are helix.
  (c) Share of the residues of a chain that are strand.
  (d) Mean number of residues between two consecutive helices or strands in a chain.
  (e) Mean length of the helices of a chain.
  (f) Torsion angle of four consecutive C$\alpha$ atoms within the helices.
  (g) Designability of each set, with Wilson intervals. The grey line is the designable share of the PDB backbones.
  (h) Designability against the mean coil share of a set, with an arrow from the set as trained to the set annealed or noise-scaled of the same model.}
  \label{fig:case-study-descriptors}
\end{figure}

We plot summary statistics of the secondary structure of the two sets of each model in \cref{fig:case-study-descriptors}, to see how the sampling modification changes the generated backbones.
In panels (a) to (f), the sets as trained lie closer to the PDB backbones than the modified sets in almost every statistic, while the modified sets move away from them towards more regular structure.
The coil share and the loop length fall for every model.
Most also have longer and more regular helices, and several generate no or almost no strands.
Indeed, many of the modified samples in \cref{fig:case-study-examples} are neatly stacked helix bundles with very short loops between the helices.
Panels (g) and (h) show the large rise in designable share, which comes with the fall in coil share.
Coil makes the backbone shape much more irregular, and is therefore presumably harder to generate well.

Note that these PDB backbones are short chains from filtered training sets, and their designable share is higher than that of the longer natural chains \citet{faltings2025protein} test.

\subsection{Structural diversity}\label{sec:structural_diversity}

To understand the trade-off between designability and structural diversity, we cluster the backbones of each set by their TM-score.
We use the threshold of $0.5$, since ``protein pairs with a TM-score $>0.5$ are mostly in the same fold while those with a TM-score $<0.5$ are mainly not in the same fold'' \citep{xu2010how}.
Two structures are in the same fold when the secondary structure elements in their core have a similar arrangement in space and are connected in the same order.
\citet{yim2023se} and \citet{geffner2025proteina} use the same threshold when they cluster samples to measure diversity.
We compute the TM-score of every pair of chains in a set with TM-align \citep{zhang2005tm} and cluster them by a greedy cover.
The chain with the most unclustered neighbours at a TM-score of at least $0.5$ becomes a cluster centre and takes these neighbours, and this repeats until every chain is in a cluster.

\begin{figure}[t]
  \centering
  \includegraphics[width=\textwidth]{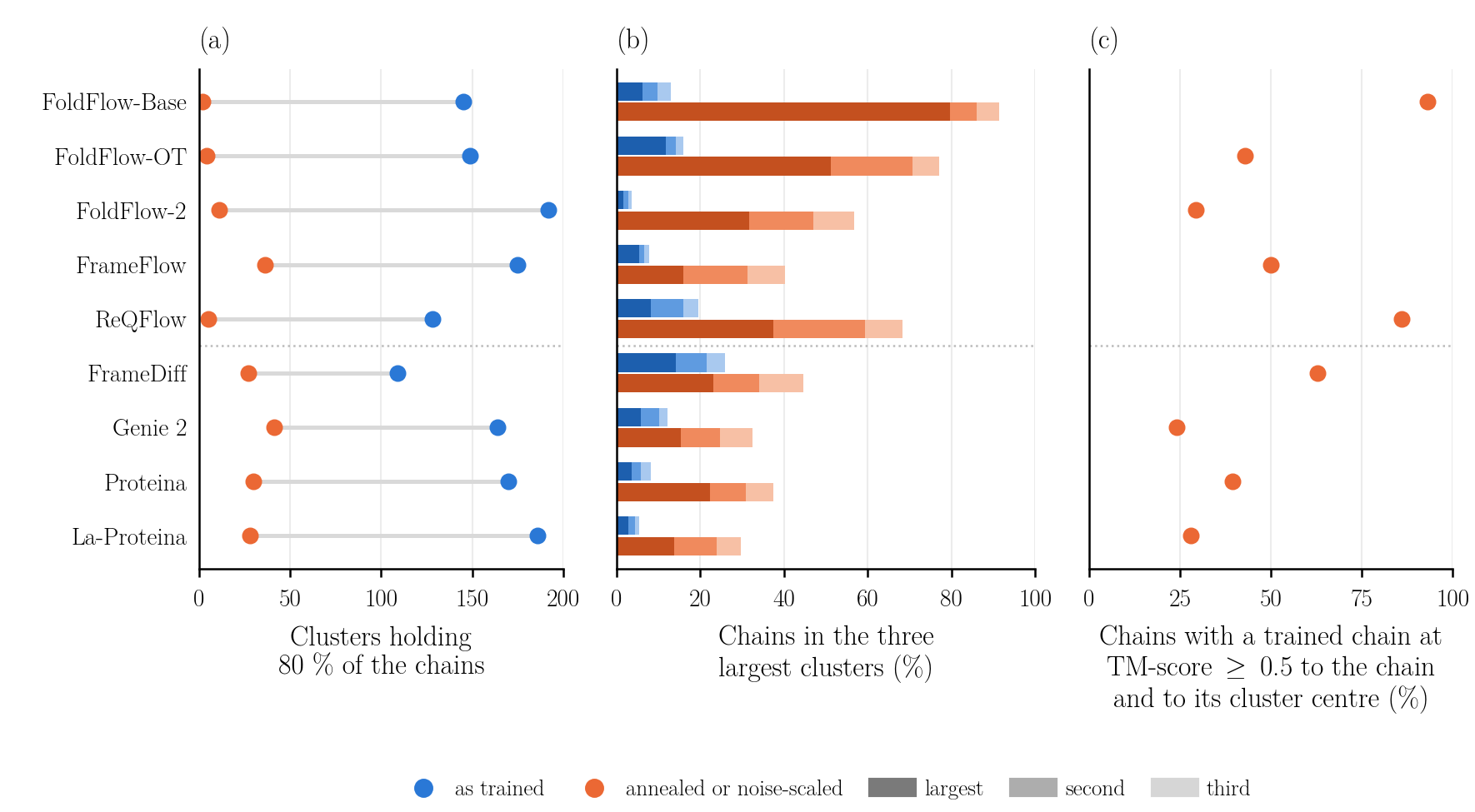}
  \caption{Clusters of the backbones generated by each model, as trained and annealed or noise-scaled.
  (a) Number of clusters that hold $80\,\%$ of the chains.
  (b) Share of the chains in the three largest clusters.
  (c) Share of the annealed or noise-scaled chains with a chain from the same model's set as trained at TM-score at least $0.5$ to both the chain and its cluster centre.
  The dotted line separates the models with inference annealing from those with noise scaling.}
  \label{fig:case-study-clusters}
\end{figure}

\begin{figure}[p]
  \centering
  \includegraphics[width=\textwidth]{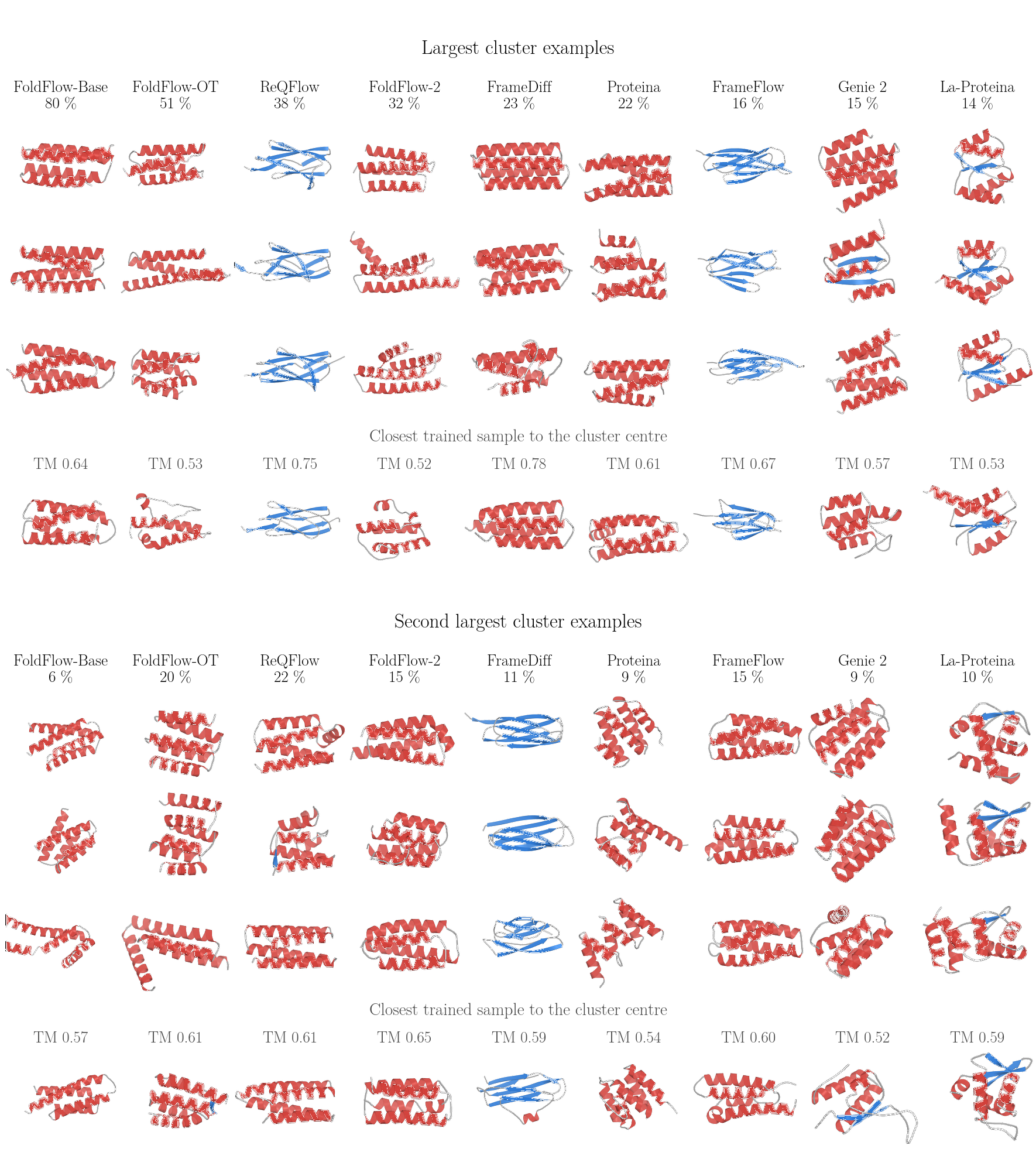}
  \caption{Examples from the two largest clusters of the annealed or noise-scaled set of each model, with the cluster's share of the generated set under the model name.
  Each block shows the cluster centre, two random members and the closest chain from the samples generated without the modification (as trained).
  Helices are red, strands blue and coil grey.}
  \label{fig:case-study-examples}
\end{figure}

\Cref{fig:case-study-clusters} shows the clustering results.
Panels (a) and (b) show the fall in the number of clusters and the rise in the share of the largest clusters for every model.
A single cluster holds most of the FoldFlow-Base set and half of the FoldFlow-OT set.
Together with the statistics of \cref{sec:designability}, we see that the modified samplers concentrate on a few regular shapes.
\Cref{fig:case-study-examples} shows examples from the two largest clusters of each modified set.
One would then naturally ask whether the samples as trained already contain such shapes, in which case the modification only re-weights shapes the model already generates.
In panel (c) we plot the share of the chains of each modified set with a chain from the same model's set as trained at a TM-score of at least $0.5$ to both the chain and its cluster centre.
For FoldFlow-Base and ReQFlow most chains of the modified set have such a partner, so for these models the modification seems to mostly re-weight existing shapes.
For FrameDiff the share is lower, for the other models it is at most a half, and it is lowest for FoldFlow-2, Genie 2 and La-Proteina.
The partners are searched among only the 256 chains of the set as trained, so these shares are a lower bound.
The drop in diversity that comes with the gain in designability is therefore partly a collapse onto shapes the model already generates, to a degree that varies between models.

\subsection{Timing of inference annealing}\label{sec:annealing_timing}

We now take two of the models with inference annealing, FoldFlow-Base and FrameFlow, and study how it changes the trajectory of a sample.
Recall from \cref{sec:sampler_modifications} that inference annealing multiplies the right-hand side of the rotation ODE by $10(1-t)$, so the rotations move towards their predicted values faster than under the trained field for $t<0.9$, by a factor of up to ten at $t=0$.
The translation part of the ODE is left unchanged, but the network now sees states whose rotations are at a lower noise level than their translations.
Such states never occur in training, so we cannot predict from theory how the translation output of the network responds.
To find at which point of the trajectory the more regular and repeated shapes of \cref{sec:designability,sec:structural_diversity} arise, we apply the modification to only part of it.
We integrate with one field up to a switch time and with the other from there to the end, from the same prior draws.

\begin{figure}[t]
  \centering
  \includegraphics[width=\textwidth]{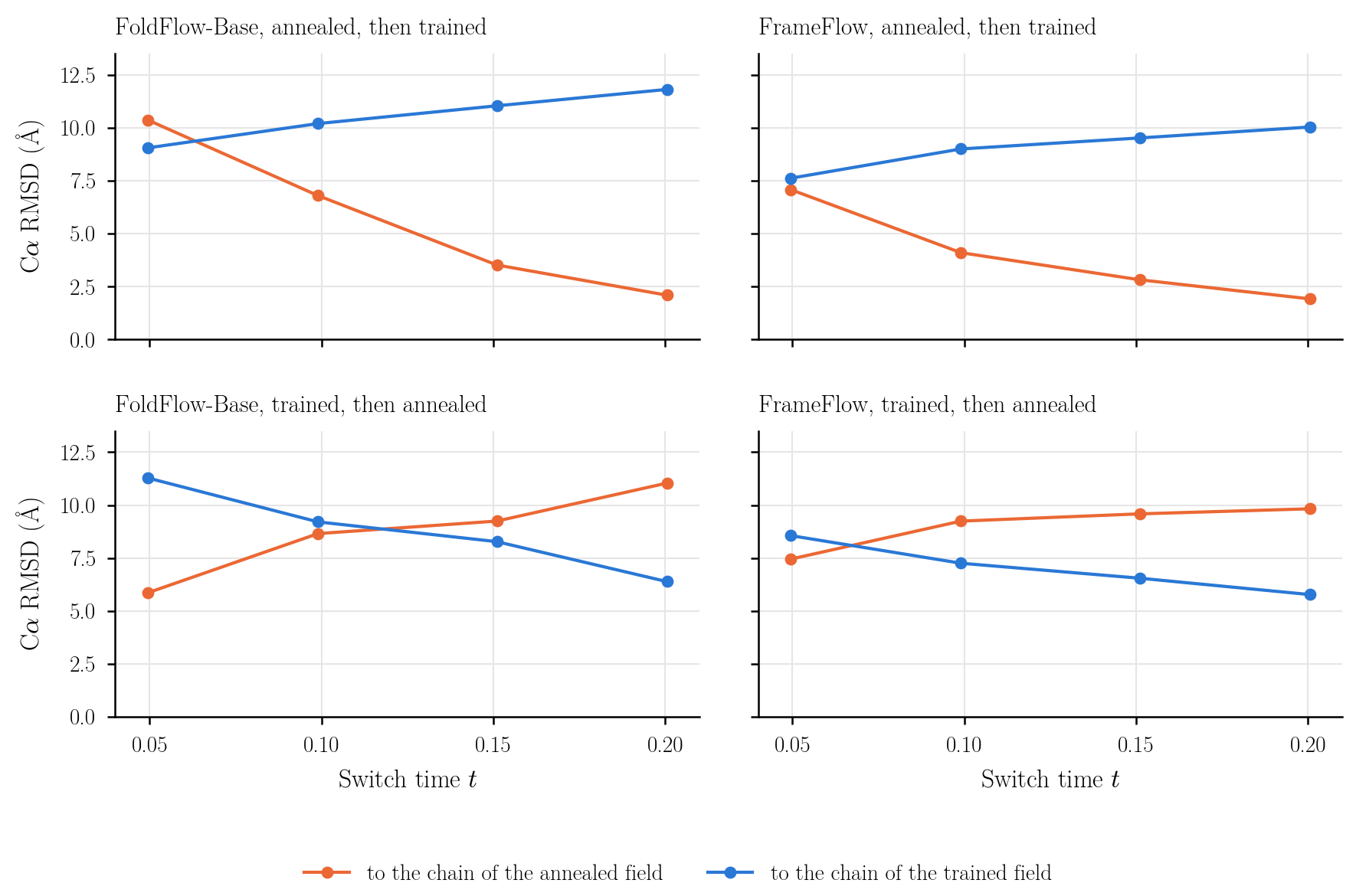}
  \caption{C$\alpha$ RMSD, without superposition, of chains generated with the annealed field up to the switch time and the trained field after it (top row), or the reverse (bottom row), to the chains generated from the same prior draws with and without inference annealing over the whole trajectory.
  The integration runs from $t=0$ at the prior to $t=0.99$ over 400 steps.
  The lines are medians over 32 draws.
  In practice, a C$\alpha$ RMSD below $2\,\text{\AA}$ is taken to mean the same backbone (\cref{sec:protein_metrics}), while two unrelated backbones of this length are typically around $14\,\text{\AA}$ apart.}
  \label{fig:case-study-switching}
\end{figure}

\Cref{fig:case-study-switching} shows how far the resulting chains end from the chains of the annealed and of the trained field alone.
With the annealed field for the first fifth of the integration and the trained field for the rest, the chains end close to the chains of the annealed field (top row).
The shape is therefore largely decided within the first fifth of the integration, where the annealed field moves the rotations many times faster than the trained one.
The reverse order ends nearer the chains of the trained field, but not as near, so the late annealing still influences the final shape (bottom row).

\FloatBarrier
\section{Lie groups}\label{app:lie-groups}

\subsection{Lie groups and Lie algebras}
\label{sec:lie-groups}

A \emph{Lie group} $G$ is a smooth manifold equipped with a group structure such that multiplication and inversion are smooth.
Let $e\in G$ denote the group identity, and let $T_gG$ denote the tangent space of $G$ at $g\in G$.
The \emph{Lie algebra} of $G$ is the tangent space at the identity,
\[
    \mathfrak g:=T_eG,
\]
equipped with a bilinear, antisymmetric Lie bracket
\[
    [\cdot,\cdot]:
    \mathfrak g\times\mathfrak g\to\mathfrak g.
\]

For $h\in G$, \emph{left translation} by $h$ is the map
\[
    L_h:G\to G,
    \qquad
    L_h(g):=hg.
\]
Its differential, which we write $(L_h)_*$ instead of $(dL_h)_g$, maps tangent spaces according to
\[
    (L_h)_*:T_gG\to T_{hg}G.
\]
Because of the group structure, a tangent vector $v\in T_gG$ may be viewed as the element
\[
    (L_{g^{-1}})_*v\in T_eG=\mathfrak g,
\]
which we call the \emph{left-trivialisation} of $v$.
Equivalently, there is a unique $\xi\in\mathfrak g$ such that
\[
    v=(L_g)_*\xi.
\]
The Lie group structure therefore allows tangent vectors at different points of $G$ to be represented in the fixed vector space $\mathfrak g$.

Following \citet{lee2020path}, we introduce the exponential and logarithm maps associated with a Lie group.
A \emph{one-parameter subgroup} of $G$ is a smooth curve $\gamma:\mathbb R\to G$ satisfying
\[
    \gamma(s+t)=\gamma(s)\gamma(t)
\]
for all $s,t\in\mathbb R$.
For each $X\in\mathfrak g$, there exists a unique one-parameter subgroup $\gamma_X$ such that
\[
    \gamma_X(0)=e,
    \qquad
    \dot\gamma_X(0)=X.
\]
The \emph{exponential map} is defined by
\[
    \exp:\mathfrak g\to G,
    \qquad
    \exp(X):=\gamma_X(1).
\]
Equivalently,
\[
    \gamma_X(t)=\exp(tX).
\]

There exist neighbourhoods $U\subset\mathfrak g$ of $0$ and $V\subset G$ of $e$ such that the restriction of $\exp$ to $U$ is a bijection onto $V$.
Its inverse is the \emph{logarithm map}
\[
    \log:V\to U,
    \qquad
    \log(g):=\exp^{-1}(g),
\]
where $\exp^{-1}$ denotes the inverse of the restriction of $\exp$ to $U$.
From now on, all elements of $G$ to which $\log$ is applied are assumed to lie in $V$.

A \emph{matrix Lie group} is a Lie group of invertible square matrices of a fixed size under matrix multiplication, embedded as a submanifold in the space of such matrices.
The rotation and rigid motion groups of \cref{sec:so3-se3} are of this kind.
For a matrix Lie group the Lie algebra $\mathfrak g$ is a space of matrices of the same size, and the bracket of $X,Y\in\mathfrak g$ is the commutator,
\[
    [X, Y] := XY - YX.
\]
The differential of left translation by $h$ is left multiplication by $h$, $(L_h)_*v = hv$.
A tangent vector $v\in T_gG$ is therefore represented in $\mathfrak g$ by the matrix product $g^{-1}v$.
For the velocity $\dot\gamma_t$ of a curve $\gamma$ in $G$, this element of $\mathfrak g$ is $\gamma_t^{-1}\dot\gamma_t$.
For a matrix Lie group, $\log$ is the matrix logarithm and $\exp$ is the matrix exponential, which for $X\in\mathfrak g$ is the series
\[
    \exp(X) = \sum_{k \geq 0} \frac{X^k}{k!}.
\]

For $X\in\mathfrak g$, the \emph{adjoint map} is
\[
    \mathrm{ad}_X : \mathfrak g \to \mathfrak g,
    \qquad
    \mathrm{ad}_X Y := [X, Y].
\]

Intuitively, $\exp(X)$ is the point reached at time one by the curve that starts at the identity and whose left-trivialised velocity is $X$ at every time.

\subsection{The matrix Lie groups \texorpdfstring{$\mathrm{SO}(3)$}{SO(3)} and \texorpdfstring{$\mathrm{SE}(3)$}{SE(3)}}
\label{sec:so3-se3}

We now describe the two matrix Lie groups used in this paper, together with closed forms for their group operations, exponential and logarithm.
Rotations of $\mathbb{R}^3$ form the group $\mathrm{SO}(3)$ of $3\times3$ orthogonal matrices with determinant one, whose Lie algebra $\mathfrak{so}(3)$ consists of the skew-symmetric matrices.
Rigid motions, a rotation followed by a translation, form the group $\mathrm{SE}(3)$.
An element of $\mathrm{SE}(3)$ is written as
\[
M=
\begin{pmatrix}
R & x\\
0 & 1
\end{pmatrix},
\qquad R\in \mathrm{SO}(3),\quad x\in \mathbb{R}^3,
\]
acting on $y\in\mathbb{R}^3$ by
\[
M\cdot y = Ry+x.
\]
In terms of $R$ and $x$, the inverse of $M\in\mathrm{SE}(3)$ and the composition of two elements $M_a,M_b\in\mathrm{SE}(3)$ are
\[
M^{-1}=
\begin{pmatrix}
R^\top & -R^\top x\\
0 & 1
\end{pmatrix},
\qquad
M_aM_b=
\begin{pmatrix}
R_aR_b & x_a+R_ax_b\\
0 & 1
\end{pmatrix}.
\]

We write an element of the Lie algebra $\mathfrak{se}(3)$ of $\mathrm{SE}(3)$ in coordinates as a translational part $\rho$ and a rotational part $\theta$,
\[
\xi=
\begin{pmatrix}
\rho\\
\theta
\end{pmatrix}\in \mathbb{R}^6,
\qquad
\xi^\wedge=
\begin{pmatrix}
[\theta]_\times & \rho\\
0 & 0
\end{pmatrix}\in \mathfrak{se}(3),
\]
where
\[
[\theta]_\times :=
\begin{pmatrix}
0 & -\theta_3 & \theta_2\\
\theta_3 & 0 & -\theta_1\\
-\theta_2 & \theta_1 & 0
\end{pmatrix},
\qquad
[\theta]_\times y = \theta\times y.
\]
The \emph{hat map} $\xi\mapsto\xi^\wedge$ is a linear bijection from $\mathbb R^6$ onto $\mathfrak{se}(3)$, with inverse $(\cdot)^\vee$.
The same symbols denote the bijection between $\mathbb R^3$ and $\mathfrak{so}(3)$, where $\theta^\wedge=[\theta]_\times$.
In these coordinates the bracket of $\mathfrak{so}(3)$ is the cross product,
\[
    [\theta_a^\wedge, \theta_b^\wedge] = (\theta_a \times \theta_b)^\wedge.
\]
For both groups we write $\exp(\xi)$ for $\exp(\xi^\wedge)$ and $\log(M)$ for $\log(M)^\vee$, so that the two maps act on coordinates.

The exponential and logarithm maps of $\mathrm{SE}(3)$ have the closed forms \citep{sol2018micro}
\[
\exp(\xi)=
\begin{pmatrix}
\exp(\theta) & V(\theta)\rho\\
0 & 1
\end{pmatrix},
\qquad
\log(M)=
\begin{pmatrix}
V(\theta)^{-1}x\\
\log(R)
\end{pmatrix},
\]
where $\phi:=\|\theta\|$, with $\theta=\log(R)$ in the formula for $\log(M)$, and
\[
\exp(\theta)
=
I_3
+\frac{\sin\phi}{\phi}[\theta]_\times
+\frac{1-\cos\phi}{\phi^2}[\theta]_\times^2,
\]
\[
\log(R)
=
\frac{\phi}{2\sin\phi}(R-R^\top)^\vee,
\qquad
\phi=\cos^{-1}\!\left(\frac{\operatorname{tr}(R)-1}{2}\right),
\]
\[
V(\theta)
=
I_3
+\frac{1-\cos\phi}{\phi^2}[\theta]_\times
+\frac{\phi-\sin\phi}{\phi^3}[\theta]_\times^2,
\]
and
\[
V(\theta)^{-1}
=
I_3
-\frac12[\theta]_\times
+\left(
\frac{1}{\phi^2}
-\frac{1+\cos\phi}{2\phi\sin\phi}
\right)[\theta]_\times^2.
\]
Here $\phi$ is the rotation angle of $R$, and the formula for $\log(R)$ is defined for $0<\phi<\pi$.
At $\phi=0$ the coefficients, such as $\sin\phi/\phi$, are replaced by their limits as $\phi\to 0$.
A rotation by $\pi$ about an axis is the same as a rotation by $\pi$ about the opposite axis, so at $\phi=\pi$ the logarithm is not unique.
We therefore take the rotations with $\phi<\pi$ as the neighbourhood $V$ of \cref{sec:lie-groups} for $\mathrm{SO}(3)$, and the elements of $\mathrm{SE}(3)$ whose rotation has $\phi<\pi$ as the neighbourhood $V$ for $\mathrm{SE}(3)$.

An element of $\mathrm{SE}(3)^N$ is
\[
g=(M_1,\dots,M_N),\qquad M_i\in \mathrm{SE}(3),
\]
and its tangent vectors are identified with
\[
\xi=(\xi_1,\dots,\xi_N)\in \mathbb{R}^{6N},
\qquad \xi_i\in \mathbb{R}^6.
\]
All group operations, as well as $\exp$ and $\log$, are applied componentwise.
The signature kernel of \cref{sec:backbone_kernel} is computed on $\mathrm{SE}(3)$, while the generative models of \cref{sec:backbone_models} are trained on the \emph{direct product} $\mathrm{SO}(3)\times\mathbb R^3$, in which composition works as
\[
    (R_a, x_a)\cdot(R_b, x_b) = (R_aR_b,\; x_a + x_b).
\]
The product has the same manifold and the same coordinates $\xi=(\rho,\theta)$ as $\mathrm{SE}(3)$, but its exponential acts on each factor separately, $\exp(\xi) = (\exp(\theta), \rho)$, with hat map $\xi^\wedge:=(\theta^\wedge,\rho)$.

\subsection{Paths on Lie groups}
\label{sec:paths-lie-groups}

Let $\gamma:[a,b]\to G$ be a differentiable path.
Its derivative at time $t$ is a tangent vector
\[
    \dot\gamma_t\in T_{\gamma_t}G.
\]
Following the notation of \citet{lee2020path}, we write
\[
    \gamma'_t
    :=
    (L_{\gamma_t^{-1}})_*\dot\gamma_t
    \in\mathfrak g
\]
for the left-trivialised derivative.
Equivalently,
\[
    \dot\gamma_t=(L_{\gamma_t})_*\gamma'_t.
\]

\begin{definition}[Piecewise regular path]
Let $G$ be a Lie group.
A continuous path $\gamma:[a,b]\to G$ is called \emph{regular} if its derivative $\gamma'_t$ is continuous and nonvanishing on $[a,b]$.
The path $\gamma$ is called \emph{piecewise regular} if there exists a finite partition
\[
    a=t_0<t_1<\cdots<t_n=b
\]
such that $\gamma'_t$ is continuous, bounded and nonvanishing on each open subinterval $(t_{i-1},t_i)$.
We denote the space of piecewise regular paths from $[a,b]$ into $G$ by $\mathcal{P}([a,b],G)$.
\end{definition}

From now on, we assume $\gamma\in\mathcal{P}([a,b],G)$.

A discrete time series in $G$ may be interpreted as a continuous path by \emph{exponential interpolation}.
Let $\hat\gamma=(\hat\gamma_0,\ldots,\hat\gamma_K)$ with $\hat\gamma_i\in G$, and map each relative increment $\hat\gamma_i^{-1}\hat\gamma_{i+1}$ to the Lie algebra by defining
\[
    \hat\gamma'_i
    :=
    \log\left(\hat\gamma_i^{-1}\hat\gamma_{i+1}\right)
    \in\mathfrak g,
    \qquad
    i=0,\ldots,K-1.
\]
Since $\log$ is defined only on $V$, consecutive observations must be close enough that each increment $\hat\gamma_i^{-1}\hat\gamma_{i+1}$ lies in $V$.
Consecutive observations are also assumed distinct, so that $\hat\gamma'_i\neq0$.
The exponential interpolation is
\[
    \gamma_t
    :=
    \hat\gamma_i
    \exp\left((t-i)\hat\gamma'_i\right),
    \qquad
    t\in[i,i+1].
\]
It satisfies $\gamma_i=\hat\gamma_i$ and $\gamma_{i+1}=\hat\gamma_{i+1}$, and its left-trivialised derivative is constant on each open interval:
\[
    \gamma'_t=\hat\gamma'_i,
    \qquad
    t\in(i,i+1).
\]

\FloatBarrier
\section{Signatures and signature kernels}\label{app:signatures}\label{sec:extra-sig}

Signature kernels \citep{kiraly2019kernels, salvi2021signature, salvi2021higher} are one of several ways in which signatures are used in machine learning, next to generative models \citep{barancikova2025sigdiffusions, issa2024non, xu2026improving} and deep learning \citep{kidger2019deep, morrill2021neural, cirone2023neural, cirone2024theoretical}.
Signatures have also been applied to healthcare \citep{perez2018signature, morrill2020utilization, das2026detecting}, speech emotion recognition \citep{wang2019path}, human action recognition \citep{yang2022developing}, anomaly detection \citep{shao2020dimensionless}, cybersecurity \citep{cochrane2021sk} and quantitative finance \citep{arribas2020sig, horvath2023optimal, pannier2024path}, and we refer to \citet{chevyrev2016primer}, \citet{lyons2023signature} and \citet{fermanian2023new} for surveys.

\subsection{The signature}\label{section:log-sig}

The \emph{tensor algebra} over $\mathbb R^d$ is the space of formal series of tensors of every order,
\begin{equation*}
    T((\mathbb R^d)) := \prod_{k=0}^{\infty}(\mathbb R^d)^{\otimes k}, \qquad (\mathbb R^d)^{\otimes 0} := \mathbb R,
\end{equation*}
where $\otimes$ denotes the tensor product of vector spaces.

Let $x : [a,b] \to \mathbb{R}^d$ be a continuous and piecewise continuously differentiable time series on the time interval $[a,b]$.
We also refer to this object as a \textit{path}.
For $a \leq t \leq b$ and $k \geq 1$, the level-$k$ signature tensor of $x$ over $[a,t]$ is the $k$-fold iterated integral
\begin{equation}\label{niters}
    S(x)^{(k)}_{a,t} := \int_{a<t_1<\dots<t_k<t} dx_{t_1}\otimes\dots\otimes dx_{t_k} \in (\mathbb R^d)^{\otimes k}, \qquad S(x)^{(0)}_{a,t} := 1,
\end{equation}
and the \emph{signature} of $x$ over $[a,t]$ is the collection of all of its levels,
\begin{equation}\label{eqn:step-n-sig}
    S(x)_{a,t} := \left(1, S(x)^{(1)}_{a,t}, S(x)^{(2)}_{a,t}, \dots\right) \in T((\mathbb R^d)).
\end{equation}

Since $dx_t=\dot x_t\,dt$, each level is an integral over a simplex of tensor products of derivatives,
\begin{equation*}
    S(x)^{(k)}_{a,t} = \int_{a<t_1<\dots<t_k<t} \dot x_{t_1}\otimes\dots\otimes \dot x_{t_k}\, dt_1 \dots dt_k.
\end{equation*}
When the interval is the whole domain of the path we often write $S(x)$ for $S(x)_{a,b}$.

\subsection{Properties of the signature}\label{section:sig-properties}

We state the three properties of the signature that are used in \cref{sec:backbone_kernel}.

\paragraph{Invariance under reparametrisations} The signature is \emph{invariant under reparametrisations} \citep[Section 1.2.1]{cass2024lecture}, so it records the order in which the path visits its points but not the speed at which it does so.
If this property is not required, one can augment the path with time as an additional channel, which removes the invariance and keeps the timing of the observations.

\paragraph{Factorial decay} The coefficients of the signature decay factorially with the level \citep[Proposition 1.2.3]{cass2024lecture}, and for a path of finite length they satisfy
\begin{equation*}
    \left\| S(x)^{(k)}_{a,b} \right\| \leq \frac{\|x\|_{1,[a,b]}^k}{k!}, \qquad \|x\|_{1,[a,b]} := \int_a^b \|\dot x_t\|\, dt,
\end{equation*}
where $\|x\|_{1,[a,b]}$ is the length of $x$ and the norm on the left is the Euclidean norm on $(\mathbb R^d)^{\otimes k}$.
The levels above a high enough truncation level therefore contribute little to the norm of the signature.

\paragraph{Uniqueness} Within certain classes of paths, the signature determines the path. One such class is the paths that start at the same point and have a common strictly monotone coordinate \citep[Proposition 1.2.4]{cass2024lecture}.
Which paths of bounded variation share a signature is characterised in \citet{hambly2010uniqueness}.

Proofs of these properties are in \citet[Chapter 1]{cass2024lecture}.

\subsection{Signature kernels and two-sample tests}\label{section:sig-kernel}

We now describe how one can use the signature to measure the similarity between two paths, and between two distributions of paths.
For two paths, this similarity is the \emph{signature kernel}, the inner product of their signatures over all levels.
For two distributions, a distance called the maximum mean discrepancy (MMD) is induced by the kernel.
One can use the MMD either as a distance between distributions, or within a two-sample statistical test, which asks whether two sets of paths were drawn from the same distribution.

The Euclidean inner product on $\mathbb R^d$ induces an inner product on each tensor power $(\mathbb R^d)^{\otimes\ell}$, given on pure tensors by
\[
    \langle u_1\otimes\cdots\otimes u_\ell,\, v_1\otimes\cdots\otimes v_\ell\rangle_{(\mathbb R^d)^{\otimes\ell}} = \prod_{i=1}^\ell \langle u_i, v_i\rangle_{\mathbb R^d}
\]
and extended bilinearly.
At level $0$, where the tensors are scalars, it is the product of the two numbers.
Let $x, y : [a,b] \to \mathbb R^d$ be continuous and piecewise continuously differentiable paths, and let $s, t \in [a,b]$ be end times for $x$ and $y$.
The signature kernel of $x$ and $y$ is
\begin{equation}\label{eqn:sig-kernel}
    k(x,y)_{s,t} := \sum_{\ell\geq 0}\left\langle S(x)^{(\ell)}_{a,s},\, S(y)^{(\ell)}_{a,t}\right\rangle_{(\mathbb R^d)^{\otimes \ell}}, \qquad s,t\in[a,b].
\end{equation}
Here $S(x)^{(\ell)}_{a,s}$ is the level-$\ell$ tensor of the signature \eqref{eqn:step-n-sig} of $x$ over $[a,s]$, and we write $k(x,y) := k(x,y)_{b,b}$ for the kernel of the two whole paths.
The series converges by the factorial decay of the signature described in \cref{section:sig-properties}.
Computing it directly would, however, require the two full signatures, which are infinite sequences of tensors.
For computing the kernel truncated at level $n$ of piecewise linear paths without having to directly calculate the signatures, \citet{kiraly2019kernels} derive a dynamic programming algorithm whose cost is quadratic in the number of time points.

\citet{salvi2021signature} showed that, as a function of the end times $s$ and $t$, the kernel solves a \emph{Goursat problem}, a second-order partial differential equation with boundary conditions on $s=a$ and $t=a$,
\begin{equation}\label{eqn:goursat}
    \frac{\partial^2}{\partial s\,\partial t}\,k(x,y)_{s,t} = \langle \dot x_s, \dot y_t\rangle_{\mathbb R^d}\, k(x,y)_{s,t}, \qquad k(x,y)_{a,t} = k(x,y)_{s,a} = 1,
\end{equation}
where $\dot x_s$ and $\dot y_t$ are the derivatives of the two paths.
The boundary values are $1$, since at $s=a$ or $t=a$ one of the signatures is the identity element $\mathbf 1$ and only the level-$0$ term of \eqref{eqn:sig-kernel} remains.

The kernel can therefore be computed by solving \eqref{eqn:goursat} with a finite-difference scheme on a grid in $(s,t)$, filled from the boundary lines to the corner $(b,b)$ \citep{salvi2021signature}.
For piecewise linear paths, the derivatives are constant between time points, so the only input to the scheme is the inner product of each increment of $x$ with each increment of $y$.
The cost is therefore quadratic in the number of time points.

More generally, a kernel of the form $k(x,y) = \langle\Phi(x),\Phi(y)\rangle_{\mathcal H}$ compares two objects through their images under a \emph{feature map} $\Phi$ into a Hilbert space $\mathcal H$.
For the signature kernel, $\Phi$ is the signature, and the inner product on $\mathcal H$ is the sum over levels in \eqref{eqn:sig-kernel}.
A distribution $p$ on paths of length at most some $L$ can then be represented by the mean of its features, the \emph{mean embedding} $\mu_p := \mathbb E_{x\sim p}\,\Phi(x)\in\mathcal H$.
The \emph{maximum mean discrepancy} (MMD) between two distributions $p$ and $q$ is the distance between their mean embeddings, $\mathrm{MMD}(p,q) := \|\mu_p - \mu_q\|_{\mathcal H}$ \citep{gretton2008kernel}.
Expanding the square of the norm, with $x,x'$ independent draws from $p$ and $y,y'$ independent draws from $q$, this becomes
\begin{equation}\label{eqn:mmd}
    \mathrm{MMD}^2(p,q) = \mathbb E_{x,x'\sim p}\,k(x,x') - 2\,\mathbb E_{x\sim p,\,y\sim q}\,k(x,y) + \mathbb E_{y,y'\sim q}\,k(y,y').
\end{equation}
The MMD therefore needs only values of the kernel and not the features themselves, and for the signature kernel these values are computed with the scheme above.

A kernel is \emph{characteristic} if the map $p\mapsto\mu_p$ is injective.
The MMD of a characteristic kernel is zero only when $p=q$, so it is a metric on the distributions that have a mean embedding.
The signature kernel \eqref{eqn:sig-kernel} is not characteristic in general.
For distributions on paths that start at the origin, two paths being identified when they share a signature, \citet{chevyrev2018signature} make it characteristic with a \emph{tensor normalisation}, which replaces the signature of each path $x$ by $(\lambda_x^\ell\, S(x)^{(\ell)})_{\ell\geq0}$, with a scalar $\lambda_x\in(0,1]$ chosen so that the result has norm below a fixed constant.
Since $\lambda^\ell\, S(x)^{(\ell)} = S(\lambda x)^{(\ell)}$, where $\lambda x$ is the path $t\mapsto\lambda x_t$, the normalised kernel of $x$ and $y$ is the kernel of the rescaled paths $\lambda_x x$ and $\lambda_y y$.

In practice $p$ and $q$ are known only through independent samples $x_1,\dots,x_m$ from $p$ and $y_1,\dots,y_{m'}$ from $q$.
An unbiased estimator of the squared MMD is then
\begin{equation}\label{eqn:mmd-estimator}
    \widehat{\mathrm{MMD}}^2 := \frac{1}{m(m-1)}\sum_{i\neq j} k(x_i,x_j) + \frac{1}{m'(m'-1)}\sum_{i\neq j} k(y_i,y_j) - \frac{2}{mm'}\sum_{i=1}^m\sum_{j=1}^{m'} k(x_i,y_j).
\end{equation}
When $p=q$ the estimate therefore has mean zero, and can be negative.

The kernel two-sample test \citep{gretton2008kernel} takes $p=q$ as the null hypothesis, with the estimate \eqref{eqn:mmd-estimator} as its test statistic.
The distribution of the statistic under the null hypothesis is estimated by pooling the two samples, assigning the labels at random and recomputing the statistic many times \citep{chevyrev2018signature}.
At significance level $\alpha$ the null hypothesis is rejected when the observed statistic is above the $(1-\alpha)$ quantile of the recomputed values \citep{gretton2008kernel}.
\citet{chevyrev2018signature} use this test with the signature kernel to compare laws of stochastic processes.
The signature kernel has also been used as the covariance of Gaussian processes on time series \citep{toth2019bayesian, lemercier2021siggpde}, in regression on distributions of paths \citep{lemercier2021distribution}, as a training loss for generative models of time series \citep{issa2024non}, and in conditional independence tests for stochastic processes \citep{manten2024signature}.
For a survey of the signature kernel, we refer the interested reader to \citet{lee2023signature}.

\subsection{Signatures of Lie-group-valued paths}\label{section:lie-group-sig}

So far we have only looked at paths which take values in $\mathbb R^d$.
In \cref{sec:backbone_kernel} a protein backbone is a sequence of frames represented by a path in the Lie group $\mathrm{SE}(3)$, so we now describe the signature of a path in a Lie group, as defined by \citet{lee2020path}.
We will see that it is given by taking the usual signature of a path in the Lie algebra built from the left-trivialised derivative.

The signature was defined for paths on a manifold $M$ by Chen \citep{chen1958integration, chen1977iterated}.
Let $\gamma:[a,b]\to M$ be a smooth curve, with velocity $\dot\gamma_t\in T_{\gamma_t}M$.
Here the velocities $\dot\gamma_{t_1},\dots,\dot\gamma_{t_k}$ cannot be multiplied into a common tensor space, since each lies in the tangent space of a different point.
Chen instead integrates one-forms along the path.
A \emph{one-form} $w$ on $M$ assigns smoothly to each point $p\in M$ a linear map
\[
    w_p : T_pM \to \mathbb R,
\]
so along the path $t\mapsto w_{\gamma_t}(\dot\gamma_t)$ is a scalar function, which we abbreviate as $w(\dot\gamma_t)$.
The iterated integral of the one-forms $w_1,\dots,w_k$ along $\gamma$ is
\begin{equation*}
    \int_{a<t_1<\dots<t_k<b} w_1(\dot\gamma_{t_1})\cdots w_k(\dot\gamma_{t_k})\, dt_1\dots dt_k.
\end{equation*}

Now let $G$ be a Lie group with Lie algebra $\mathfrak g$ of dimension $d$, and let $\gamma:[a,b]\to G$ be a piecewise regular path with left-trivialised derivative $\gamma'_t\in\mathfrak g$.
An element $\omega$ of the dual space $\mathfrak g^*$, i.e. a linear map $\omega:\mathfrak g\to\mathbb R$, defines a one-form on $G$ by left trivialisation,
\[
    \omega_g(v) := \omega\bigl((L_{g^{-1}})_* v\bigr),
    \qquad
    v\in T_gG,
\]
so along a path $\omega_{\gamma_t}(\dot\gamma_t)=\omega(\gamma'_t)$.
These are the \emph{left-invariant one-forms} of $G$ \citep{lee2020path}.
Fix a basis $e_1,\dots,e_d$ of $\mathfrak g$ with dual basis $\omega_1,\dots,\omega_d$, so that $\omega_i(\gamma'_t)$ is the $i$-th coordinate of $\gamma'_t$ and $\gamma'_t=\sum_{i=1}^d\omega_i(\gamma'_t)\,e_i$.
\citet{lee2020path} define the signature of $\gamma$ through the iterated integrals of these $d$ one-forms.
For a multi-index $I=(i_1,\dots,i_k)$ with entries in $\{1,\dots,d\}$,
\begin{equation*}
    S^I(\gamma)_{a,t} := \int_{a<t_1<\dots<t_k<t} \omega_{i_1}(\gamma'_{t_1})\cdots\omega_{i_k}(\gamma'_{t_k})\, dt_1\dots dt_k,
\end{equation*}
and the signature of $\gamma$ over $[a,t]$ is the formal series
\begin{equation*}
    S(\gamma)_{a,t} := 1 + \sum_{k\geq1}\,\sum_{|I|=k} S^I(\gamma)_{a,t}\; e_{i_1}\otimes\dots\otimes e_{i_k} \in T((\mathfrak g)).
\end{equation*}
This is the same object as the tensor form of \cref{section:log-sig}.
Since $\gamma'_t$ lies in the fixed vector space $\mathfrak g$ for every $t$, the tensor products $\gamma'_{t_1}\otimes\dots\otimes\gamma'_{t_k}$ all lie in $\mathfrak g^{\otimes k}$ and can be integrated.
Substituting $\gamma'_{t_j}=\sum_{i=1}^d\omega_i(\gamma'_{t_j})\,e_i$ for each of the $k$ velocities shows that the sum over the multi-indices of length $k$ is the level-$k$ tensor
\begin{equation}\label{eqn:lie-sig}
    S(\gamma)^{(k)}_{a,t} = \int_{a<t_1<\dots<t_k<t} \gamma'_{t_1}\otimes\dots\otimes\gamma'_{t_k}\, dt_1\dots dt_k \in \mathfrak g^{\otimes k}.
\end{equation}
For $G=\mathrm{SE}(3)$, take $e_i$ to be the image of the $i$-th standard basis vector of $\mathbb R^6$ under the hat map of \cref{sec:so3-se3}; the coordinates $\omega_i(\gamma'_t)$ are then the six entries of $(\gamma'_t)^\vee$.
The signature $S(\gamma)_{a,t} \in T((\mathfrak g))$ collects its levels as in \eqref{eqn:step-n-sig}, and the levels satisfy the recursion
\begin{equation}\label{eqn:lie-sig-recursion}
    S(\gamma)^{(k)}_{a,t} = \int_a^t S(\gamma)^{(k-1)}_{a,s}\otimes\gamma'_s\, ds.
\end{equation}

Let $x:[a,b]\to\mathfrak g$ be the path with $x_a=0$ and $\dot x_t=\gamma'_t$, i.e. $x_t=\int_a^t\gamma'_s\,ds$, which we call the \emph{Lie algebra path} of $\gamma$.
Since $\mathfrak g$ is a vector space of dimension $d$, $x$ is a continuous, piecewise continuously differentiable path in $\mathbb R^d$, and $S(\gamma)_{a,t}=S(x)_{a,t}$.
The signature of a path in $G$ is therefore the signature of the path in $\mathbb R^d$ given by integrating the left-trivialised derivative in the Lie algebra.

\paragraph{Invariance under left translation} Left translation by a fixed $g\in G$ moves $\gamma$ to the path $g\gamma$ with velocity $(L_g)_*\dot\gamma_t$, whose left-trivialised derivative is again $\gamma'_t$.
The signature is therefore \emph{invariant under left translation}, $S(g\gamma)_{a,t}=S(\gamma)_{a,t}$ \citep{lee2020path}.

The signature kernel of two paths in $G$ needs an inner product $\langle\cdot,\cdot\rangle_{\mathfrak g}$ on $\mathfrak g$, from which the inner products on the tensor powers $\mathfrak g^{\otimes\ell}$ are induced as in \cref{section:sig-kernel}.
For paths $\gamma,\eta:[a,b]\to G$ and end times $s,t\in[a,b]$ it is
\begin{equation}\label{eqn:lie-sig-kernel}
    k(\gamma,\eta)_{s,t} := \sum_{\ell\geq 0}\left\langle S(\gamma)^{(\ell)}_{a,s},\, S(\eta)^{(\ell)}_{a,t}\right\rangle_{\mathfrak g^{\otimes \ell}}.
\end{equation}
The series converges by factorial decay as before, with the length of each path measured by the induced norm of $\langle\cdot,\cdot\rangle_{\mathfrak g}$.
\citet{lee2020path} use the Euclidean inner product of the coordinates in a chosen basis, $\langle u,v\rangle_{\mathfrak g}:=\sum_{i=1}^d\omega_i(u)\,\omega_i(v)$.

\FloatBarrier
\section{Additional results}\label{app:kernel_results}

\subsection{Hyperparameter ablation}\label{sec:kernel_hyperparameters}

\begin{table}[t]
\centering
\scriptsize
\setlength{\tabcolsep}{2.5pt}
\resizebox{\textwidth}{!}{%
\begin{tabular}{@{}l|cccc@{}}
\hline\hline
\textbf{Perturbation} & \textbf{Inner product} & \textbf{Regulariser} & \textbf{Path length} & \textbf{Contact weight}\\
 & \underline{whitening} / standardised / unscaled & $10^{-2}$ / \underline{$10^{-3}$} / $10^{-4}$ & $9$ / \underline{$13$} / $17$ & $0$ / \underline{$0.5$} / $1$\\
\hline
More helix, $+0.08$ & $\mathbf{0.54}$ / $\mathbf{0.54}$ / $0.53$ & $\mathbf{0.56}$ / $0.54$ / $0.52$ & $\mathbf{0.58}$ / $0.54$ / $0.50$ & $\mathbf{0.56}$ / $0.54$ / $0.46$\\
More compact, $0.52\,\text{\AA}$ & $\mathbf{0.33}$ / $0.26$ / $0.26$ & $0.28$ / $\mathbf{0.33}$ / $\mathbf{0.33}$ & $\mathbf{0.41}$ / $0.33$ / $0.25$ & $0.11$ / $0.33$ / $\mathbf{0.41}$\\
Repeated proteins, $50$ distinct & $\mathbf{0.84}$ / $0.48$ / $0.39$ & $0.72$ / $0.84$ / $\mathbf{0.91}$ & $0.41$ / $0.84$ / $\mathbf{1.00}$ & $0.52$ / $0.84$ / $\mathbf{0.96}$\\
\hline
Peptide bond, $0.03\,\text{\AA}$ & $\mathbf{1.00}$ / $0.06$ / $0.06$ & $0.34$ / $\mathbf{1.00}$ / $\mathbf{1.00}$ & $\mathbf{1.00}$ / $\mathbf{1.00}$ / $0.95$ & $\mathbf{1.00}$ / $\mathbf{1.00}$ / $0.80$\\
Peptide angles, $0.75^\circ$ & $\mathbf{1.00}$ / $0.09$ / $0.08$ & $0.35$ / $\mathbf{1.00}$ / $\mathbf{1.00}$ & $\mathbf{1.00}$ / $\mathbf{1.00}$ / $0.98$ & $\mathbf{1.00}$ / $\mathbf{1.00}$ / $0.88$\\
Missing residues, $1$ residue & $\mathbf{1.00}$ / $0.08$ / $0.06$ & $1.00$ / $1.00$ / $1.00$ & $1.00$ / $1.00$ / $1.00$ & $1.00$ / $1.00$ / $1.00$\\
\hline
$\mathrm{C}\alpha$ noise, $0.2\,\text{\AA}$ & $\mathbf{1.00}$ / $0.05$ / $0.06$ & $0.36$ / $\mathbf{1.00}$ / $\mathbf{1.00}$ & $1.00$ / $1.00$ / $1.00$ & $1.00$ / $1.00$ / $1.00$\\
Torsion noise, $1.5^\circ$ & $\mathbf{0.57}$ / $0.45$ / $0.43$ & $0.54$ / $\mathbf{0.57}$ / $0.53$ & $0.47$ / $\mathbf{0.57}$ / $\mathbf{0.57}$ & $0.06$ / $0.57$ / $\mathbf{0.86}$\\
Frame rotation, $14^\circ$ & $\mathbf{1.00}$ / $0.27$ / $0.05$ & $1.00$ / $1.00$ / $1.00$ & $1.00$ / $1.00$ / $1.00$ & $1.00$ / $1.00$ / $1.00$\\
\hline
Narrower length range, SD $6$ & $0.06$ / $0.06$ / $\mathbf{0.07}$ & $0.05$ / $\mathbf{0.06}$ / $0.05$ & $0.06$ / $0.06$ / $0.06$ & $\mathbf{0.07}$ / $0.06$ / $0.06$\\
\hline\hline
 & \textbf{Normalisation} & \textbf{Time step} & \textbf{Length exponent} & \textbf{Centring}\\
 & \underline{cosine} / tensor & $0.125$ / \underline{$0.25$} / $0.5$ & $0$ / \underline{$0.5$} / $1$ & \underline{centred} / uncentred\\
\hline
More helix, $+0.08$ & $0.54$ / $0.54$ & $0.54$ / $0.54$ / $\mathbf{0.56}$ & $0.53$ / $\mathbf{0.54}$ / $0.52$ & $\mathbf{0.54}$ / $0.14$\\
More compact, $0.52\,\text{\AA}$ & $\mathbf{0.33}$ / $0.17$ & $0.31$ / $0.33$ / $\mathbf{0.35}$ & $0.30$ / $0.33$ / $\mathbf{0.34}$ & $0.33$ / $\mathbf{0.67}$\\
Repeated proteins, $50$ distinct & $\mathbf{0.84}$ / $0.56$ & $\mathbf{0.87}$ / $0.84$ / $0.79$ & $0.83$ / $0.84$ / $\mathbf{0.86}$ & $\mathbf{0.84}$ / $0.19$\\
\hline
Peptide bond, $0.03\,\text{\AA}$ & $\mathbf{1.00}$ / $0.86$ & $0.99$ / $\mathbf{1.00}$ / $0.99$ & $1.00$ / $1.00$ / $1.00$ & $\mathbf{1.00}$ / $0.10$\\
Peptide angles, $0.75^\circ$ & $\mathbf{1.00}$ / $0.86$ & $1.00$ / $1.00$ / $1.00$ & $1.00$ / $1.00$ / $1.00$ & $\mathbf{1.00}$ / $0.35$\\
Missing residues, $1$ residue & $1.00$ / $1.00$ & $1.00$ / $1.00$ / $1.00$ & $1.00$ / $1.00$ / $1.00$ & $\mathbf{1.00}$ / $0.18$\\
\hline
$\mathrm{C}\alpha$ noise, $0.2\,\text{\AA}$ & $\mathbf{1.00}$ / $0.77$ & $1.00$ / $1.00$ / $1.00$ & $1.00$ / $1.00$ / $1.00$ & $\mathbf{1.00}$ / $0.06$\\
Torsion noise, $1.5^\circ$ & $\mathbf{0.57}$ / $0.43$ & $0.50$ / $0.57$ / $\mathbf{0.62}$ & $0.53$ / $0.57$ / $\mathbf{0.58}$ & $0.57$ / $\mathbf{1.00}$\\
Frame rotation, $14^\circ$ & $\mathbf{1.00}$ / $0.88$ & $1.00$ / $1.00$ / $1.00$ & $1.00$ / $1.00$ / $1.00$ & $\mathbf{1.00}$ / $0.06$\\
\hline
Narrower length range, SD $6$ & $\mathbf{0.06}$ / $0.04$ & $0.06$ / $0.06$ / $0.06$ & $0.06$ / $0.06$ / $0.06$ & $\mathbf{0.06}$ / $0.03$\\
\hline\hline
\end{tabular}}
\caption{Detection rate of FrameSig-MMD when one setting is changed and the others are kept as in \cref{sec:kernel_evaluation_setup}.
Each row is one perturbation at the strength given in its label.
Each cell lists the detection rates for the settings in its column heading, in the same order, with the setting in use underlined in the heading and the highest rate in bold.}
\label{tab:kernel_hyperparameters}
\end{table}

We study how the detection rate of FrameSig-MMD depends on the design choices of \cref{sec:backbone_kernel}.
In \cref{tab:kernel_hyperparameters} we change one setting at a time and keep the others as in \cref{sec:kernel_evaluation_setup}, at one strength per perturbation.
For each design choice we try reasonable values around the one we use.
Whitening and centring have the largest effect.
Without whitening, FrameSig-MMD no longer detects the backbone defects, the frame rotation and the noise on the $\mathrm{C}\alpha$ positions.
Without centring, the same happens, and FrameSig-MMD also detects the rise in the helix share and the repeated proteins much less often, although it detects the more compact backbones and the torsion noise more often.
With the larger regulariser $\varepsilon=10^{-2}$, FrameSig-MMD detects the noise on the $\mathrm{C}\alpha$ positions and the defects in the peptide bond and angles much less often, while a smaller regulariser makes little difference.
The path length and the contact weight improve the detection of some perturbations at the cost of others.
A shorter path detects the rise in the helix share and the more compact backbones more often, and the repeated proteins less often.
A larger contact weight detects the more compact backbones, the torsion noise and the repeated proteins more often, and the peptide defects and the rise in the helix share less often.
The cosine normalisation detects every perturbation at least as often as the tensor normalisation of \citet{chevyrev2018signature}.
For the tensor normalisation we set the constant $C$ of \cref{sec:kernel-normalisation} to the median self-kernel of the calibration backbones.
The time step and the length exponent make little difference, and no setting detects the control with the narrower length range.
Whitening, centring and a small regulariser are therefore needed for FrameSig-MMD to detect the defects in single backbones, while the path length and the contact weight we use are a compromise between the perturbations.

\subsection{Confusion matrices of the distributional tests}\label{appendix:confusion}

\begin{figure}[p]
  \centering
  \includegraphics[width=\textwidth,height=0.86\textheight,keepaspectratio]{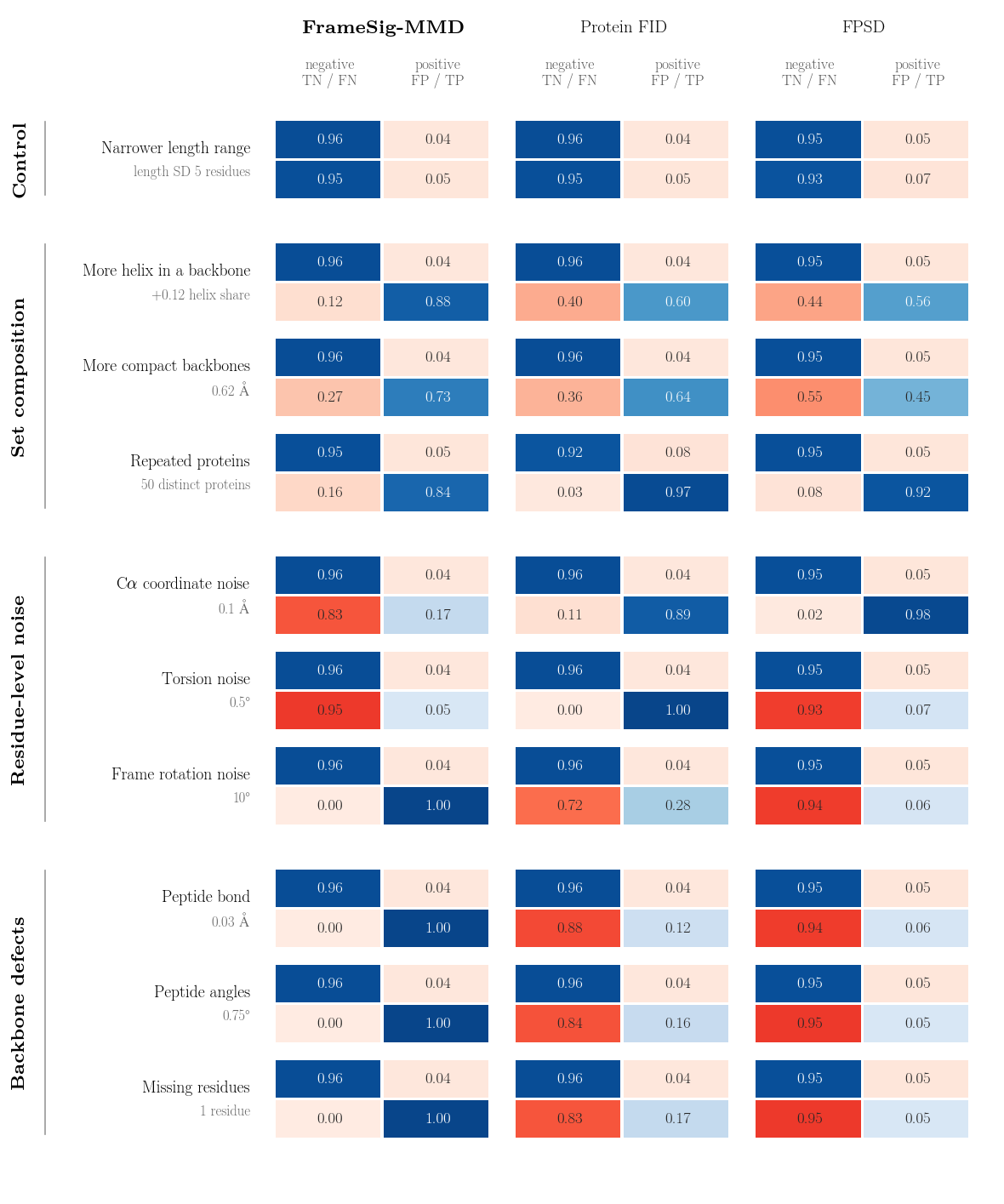}
  \caption{The confusion matrices of FrameSig-MMD, Protein FID and FPSD for each perturbation of \cref{sec:kernel_perturbations}, at the strength written under its name.
  This is the weakest strength at which one of the five distributional metrics detects at least 0.8 of the pairs, or the strongest tested when none does, so that the strength is not chosen per metric.
  The top row of each matrix holds the 500 null pairs and the bottom row the 200 test pairs.
  Sets of 100 proteins.}
  \label{fig:confusion}
\end{figure}

\Cref{fig:confusion} shows the confusion matrices of FrameSig-MMD, Protein FID and FPSD for each perturbation of \cref{sec:kernel_perturbations}.

\subsection{Sample size}\label{sec:sample_size}

\begin{figure}[t]
  \centering
  \includegraphics[width=0.5\textwidth]{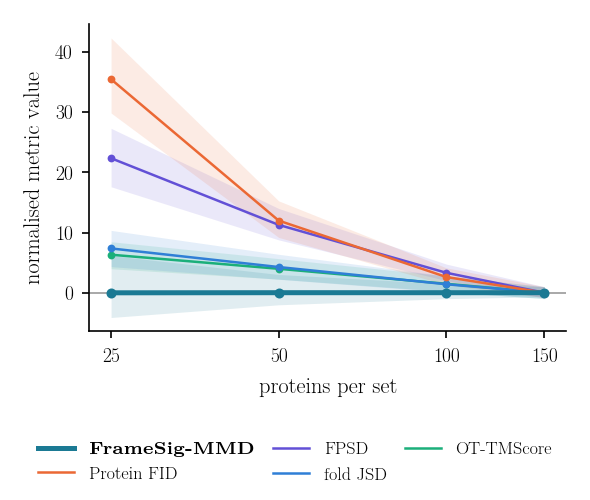}
  \caption{Value of each distributional metric on null pairs against the number of proteins per set, as the mean (line) and the 5th to 95th percentiles (band).
  Each metric is shifted and scaled so that its mean at 150 proteins is at 0 and its threshold at 150 proteins is at 1, except FrameSig-MMD, which is only scaled, since its estimator is unbiased and so its mean is zero at every set size.}
  \label{fig:sample_size}
\end{figure}

We now check how the value of each metric depends on the number of proteins in a set.
\Cref{fig:sample_size} shows the value of each distributional metric on null pairs for sets of 25 to 150 proteins.
The value of FrameSig-MMD stays centred at zero for every set size, since the MMD estimator \eqref{eqn:mmd-estimator} is unbiased.
The values of all other metrics grow as the sets get smaller, most of all for Protein FID and FPSD.
The tests of \cref{sec:kernel_perturbations} are not affected by this, since each threshold is taken from null pairs of the same size.
However, the values of these metrics computed from sets of different sizes cannot be compared directly.

\subsection{The model comparison with other inner products}\label{appendix:model-sets-scaling}

\Cref{tab:model-sets-scaling} repeats the model comparison of \cref{tab:model-sets} with the standardised and the unscaled inner products.

\begin{table}[h]
  \caption{FrameSig-MMD to the PDB backbones of the sets of \cref{tab:model-sets}, with the whitened inner product used throughout and with the standardised and the unscaled inner products of \cref{tab:kernel_hyperparameters}, all other settings unchanged.
  Each entry is given with its 95\% bootstrap interval over 1000 resamples of the generated chains and of the PDB backbones.
  The FrameSig-MMD between two draws of the PDB backbones, 256 against the other 273, is between $-0.001$ and $0.002$ with the whitened inner product and between $-0.002$ and $0.003$ with the other two (5th to 95th percentile).}
  \label{tab:model-sets-scaling}
  \centering
  \small
  \begin{tabular}{lrrr}
    \toprule
     & Whitened & Standardised & Unscaled \\
    \midrule
    \multicolumn{4}{l}{\emph{Annealed or noise-scaled}} \\
    \quad FoldFlow-Base & 0.383 $\pm$ 0.024 & 0.605 $\pm$ 0.032 & 0.633 $\pm$ 0.033 \\
    \quad FoldFlow-OT & 0.416 $\pm$ 0.035 & 0.532 $\pm$ 0.050 & 0.545 $\pm$ 0.052 \\
    \quad FoldFlow-2 & 0.289 $\pm$ 0.032 & 0.459 $\pm$ 0.044 & 0.475 $\pm$ 0.047 \\
    \quad FrameFlow & 0.063 $\pm$ 0.013 & 0.050 $\pm$ 0.016 & 0.048 $\pm$ 0.016 \\
    \quad ReQFlow & 0.151 $\pm$ 0.015 & 0.145 $\pm$ 0.019 & 0.141 $\pm$ 0.021 \\
    \quad FrameDiff & 0.121 $\pm$ 0.021 & 0.115 $\pm$ 0.032 & 0.111 $\pm$ 0.032 \\
    \midrule
    \multicolumn{4}{l}{\emph{As trained}} \\
    \quad FoldFlow-Base & 0.089 $\pm$ 0.016 & 0.116 $\pm$ 0.029 & 0.120 $\pm$ 0.032 \\
    \quad FoldFlow-OT & 0.114 $\pm$ 0.008 & 0.033 $\pm$ 0.007 & 0.025 $\pm$ 0.008 \\
    \quad FoldFlow-2 & 0.142 $\pm$ 0.014 & 0.075 $\pm$ 0.017 & 0.062 $\pm$ 0.018 \\
    \quad FrameFlow & 0.052 $\pm$ 0.008 & 0.038 $\pm$ 0.012 & 0.042 $\pm$ 0.016 \\
    \quad QFlow & 0.035 $\pm$ 0.005 & 0.045 $\pm$ 0.009 & 0.050 $\pm$ 0.010 \\
    \quad FrameDiff & 0.089 $\pm$ 0.013 & 0.053 $\pm$ 0.021 & 0.048 $\pm$ 0.022 \\
    \bottomrule
  \end{tabular}
\end{table}

\end{document}